\documentclass[letterpaper]{article} 
\usepackage{aaai2027}  
\usepackage[hyphens]{url}  
\usepackage{graphicx} 
\usepackage{natbib}  
\usepackage{caption} 
\usepackage{algorithm}
\usepackage{algorithmic}

\usepackage{newfloat}
\usepackage{listings}
\DeclareCaptionStyle{ruled}{labelfont=normalfont,labelsep=colon,strut=off} 
\floatstyle{ruled}
\newfloat{listing}{tb}{lst}{}
\floatname{listing}{Listing}

\usepackage{booktabs}

\usepackage{amsmath}

\nocopyright
\newcommand{\dataset}{Orderbench}

\title{\dataset: A Unified Benchmark for Temporal and Causal Reasoning
\\ Across Multimodal, World-Model, and Embodied AI Systems}

\author{
    Wanfang Yang\textsuperscript{\rm 1}\equalcontrib,
    Zechen Bai\textsuperscript{\rm 2}\equalcontrib,
    Weiming Han\textsuperscript{\rm 3}, 
    Zijian Zhang\textsuperscript{\rm 1},
    Rui Yan\textsuperscript{\rm 4},\\
    Fuwei Zhang\textsuperscript{\rm 3}, 
    Min Li\textsuperscript{\rm 1}, 
    Alex Jinpeng Wang\textsuperscript{\rm 1}\corresponding
}
\affiliations{
\textsuperscript{1}Central South University, Changsha, China \\
\textsuperscript{2}National University of Singapore, Singapore \\
\textsuperscript{3}North University of China, Taiyuan, China\\
\textsuperscript{4}Nanjing University of Science and Technology, Nanjing, China
}

\begin{document}

\maketitle
\begin{abstract}
Intelligent systems that operate in the real world, whether generating future predictions, executing embodied instructions, or interpreting complex visual scenes, share a common prerequisite: the ability to reason about \emph{when} and \emph{why} events occur.
Despite this shared dependency, multimodal large language models(MLLMs), world models, and vision-language-action systems(VLAs) have historically been evaluated in isolation, with no unified framework for exposing their common limitations in temporal reasoning and event progression understanding.
We introduce \dataset, which identifies temporal ordering as a natural intersection across these model families and enables task-aligned evaluation under a shared event-centric data foundation.
\dataset\ adapts this foundation to each model family's strengths: frame ranking for MLLMs, task progress estimation for VLAs, and future-frame prediction for world models.
The resulting benchmark contains 4,000 event sequences spanning the Daily Life and Robot domains.
Extensive experiments show that even advanced models struggle substantially: in the two ordering-based protocols, the best performance remains below 40\% accuracy, with gaps of approximately 10--20 percentage points between daily and robotic scenarios.
We further investigate training-free contextual and reasoning strategies, together with supervised fine-tuning.
The results show that structured context and explicit relational reasoning yield modest gains, while supervised adaptation more clearly improves complete-sequence recovery.
We believe \dataset\ will support future research on temporally robust and causally aware world models and embodied AI systems.
\end{abstract}
\begin{links}
    \link{Project}{https://csu-jpg.github.io/orderbench.github.io}
    \link{Code}{https://github.com/CSU-JPG/OrderBench}
    \link{Dataset}{https://hf.co/datasets/CSU-JPG/OrderBench}
\end{links}
\begin{figure*}[t]
    \centering
    \includegraphics[width=1.0\linewidth]{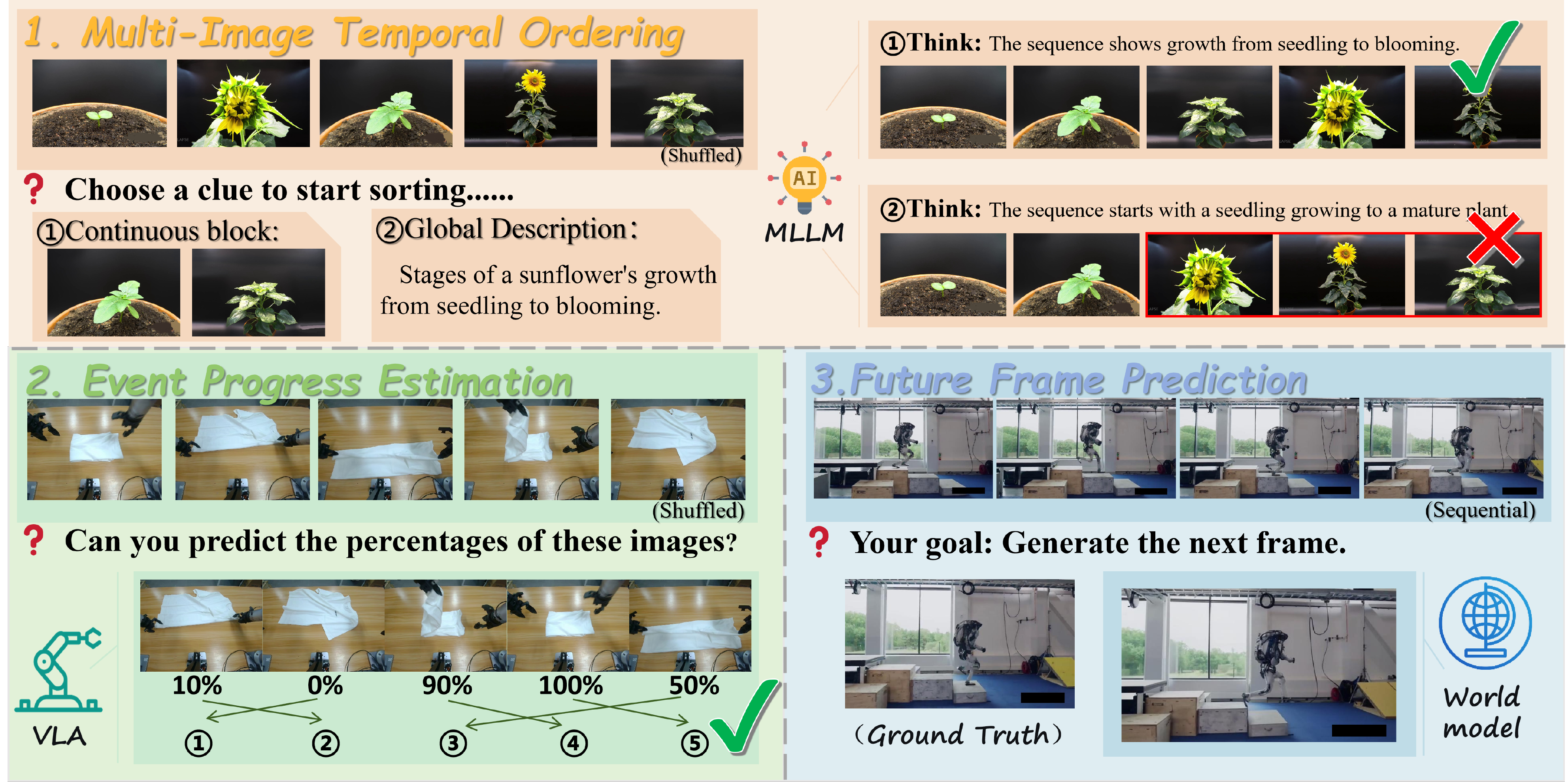}
\caption{
\textbf{Overview of the \dataset\ benchmark.}
Each sequence captures a coherent event progression from the Daily Life or Robot domain.
Built on the same event-centric data, \dataset\ provides three task-aligned protocols:
\textbf{\emph{i}. Multimodal Large Language Models} reconstruct temporal order from shuffled frames;
\textbf{\emph{ii}. Vision-Language-Action models} estimate the relative progress of event stages;
and
\textbf{\emph{iii}. World Models} anticipate and generate a plausible future state.
Together, these protocols evaluate complementary aspects of temporal and causal reasoning across multimodal, embodied, and predictive systems.
}
    \label{fig:overview}
\end{figure*}

\section{Introduction}
\label{sec:intro}

\begin{quote}
\textit{``Order is heaven's first law.''}
\begin{flushright}
--- Alexander Pope
\end{flushright}
\end{quote}

The pursuit of intelligent systems capable of operating in the real world, from multimodal large language models (MLLMs) and embodied robotic agents (Vision-Language-Action models, or VLAs) to predictive world models, hinges on a fundamental capability: \textit{reasoning about temporal dynamics and causality}~\cite{gladyshev2025temporal,yu2025t,bi2026uncle}.
World models anticipate future states, VLAs select actions to achieve goals, and MLLMs interpret event progression from visual observations.
These capabilities rely on a fine-grained understanding of temporal order, state transitions, and causal relationships in visual events.

Despite this need, existing benchmarks do not adequately assess temporal reasoning at the granularity required for real-world operation.
Many video understanding evaluations can be solved through static frame-level perception or remain limited to high-level event sequences~\cite{buch2022revisiting,liu2024etbench}.
Prior work has further shown that several benchmarks exhibit temporal bias, allowing questions to be answered from single or shuffled frames~\cite{shangguan2025tomato}.
Moreover, benchmarks for MLLMs, VLAs, and world models are often developed independently using different data sources and task definitions, hindering systematic comparisons of temporal reasoning under a shared event distribution spanning daily-life and robotic domains.

To address these limitations, we identify ``video temporal ordering'' as a natural intersection across MLLMs, VLAs, and world models, and use it as the foundation of a unified evaluation framework for temporal and causal reasoning.
Given shuffled frames from a real-world event, a model must recover a coherent progression by integrating visual evidence with world knowledge.
Although humans solve this task readily, it remains challenging for current multimodal systems~\cite{yang2024made,li2025frame}.
Real-world events often involve prerequisite relations, irreversible state transitions, and cause-before-effect constraints, requiring models to infer both temporal order and causal dependencies to recover the correct sequence.

We introduce \dataset, a large-scale benchmark built on a shared collection of event trajectories.
It contains 4,000 carefully curated five-frame sequences from two complementary domains: Daily Life, covering sports, occupational skills, science, and everyday activities, and Robot, covering object manipulation, household tasks, precision kitchen skills, and robotic sports.
The benchmark is organized into 74 subcategories to support fine-grained evaluation across diverse temporal processes.

From the shared event data, \dataset\ derives three task-aligned evaluation protocols, as illustrated in Fig.~\ref{fig:overview}:
\emph{i}. MLLMs perform temporal reconstruction through direct frame ranking;
\emph{ii}. VLAs perform goal-conditioned temporal localization through task progress estimation;
and \emph{iii}. world models perform temporal anticipation through future-frame prediction.
Together, these protocols form a unified evaluation suite grounded in the same event data and aligned with the native capabilities of each model family.

Our evaluation reveals substantial limitations in current models.
In the two ordering-based protocols, even the strongest proprietary models remain below 40\% strict sequence accuracy, with performance decreasing by approximately 10-20\% from daily-life to robotic scenarios.
Many models can accurately describe an ordered event yet fail to reconstruct the same event from shuffled frames, exposing a clear gap between static scene understanding and dynamic temporal reasoning.

We further investigate training-free elicitation and post-training adaptation strategies.
Structured contextual cues and explicit relational reasoning yield the most consistent gains, while the overall improvements remain modest.

Our contributions are as follows:
\begin{itemize}
    \item We introduce \dataset, a unified event-centric benchmark that evaluates temporal and causal reasoning across MLLMs, VLAs, and world models through three task-aligned protocols built on shared event data.

    \item We curate 4,000 carefully annotated five-frame event sequences across 74 daily-life and robotic subcategories, and benchmark representative models through cross-domain, category-level, and failure-mode analyses. The results reveal that even the strongest models remain below 40\% strict sequence accuracy in the ordering-based protocols and exhibit substantial degradation in robotic scenarios.

    \item We investigate both training-free elicitation and post-training adaptation strategies, showing that structured contextual information and relational reasoning provide the most reliable gains, although the overall improvements remain limited.
\end{itemize}

We hope \dataset\ and our analysis will inspire the development of more temporally robust and causally aware multimodal, world-model, and embodied AI systems.

\section{Related Work}
\label{sec:relatedwork}

\begin{figure*}[t]
  \centering
  \includegraphics[width=1.0\linewidth]{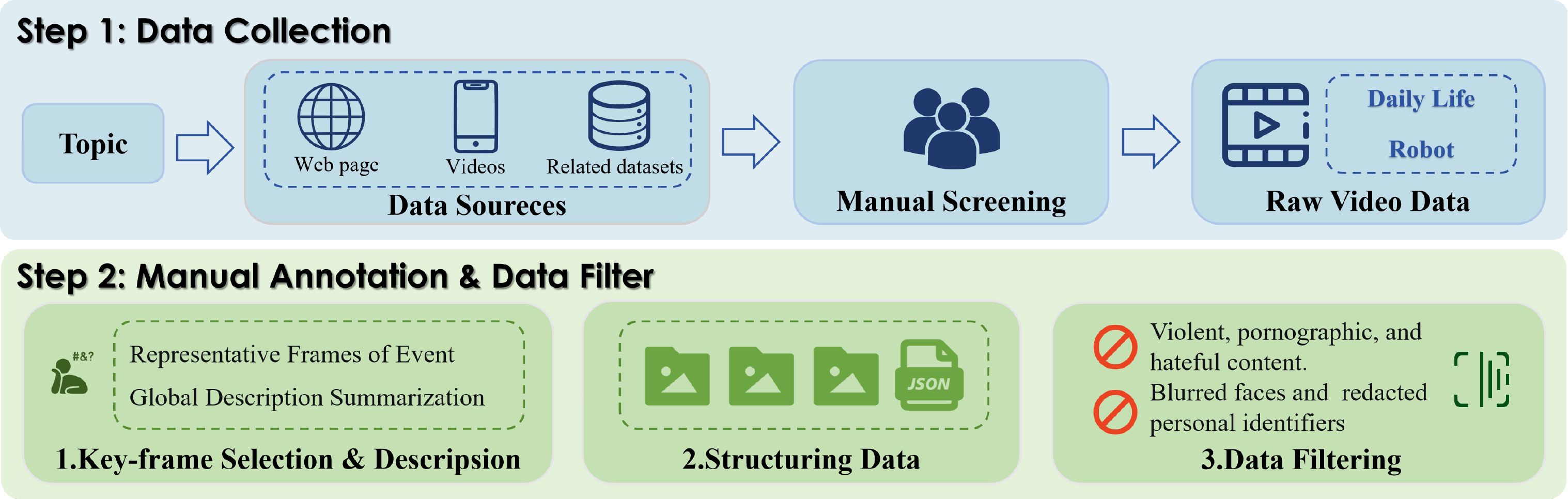}
    \caption{
    \textbf{Data construction and quality-control pipeline.}
    We collect candidate videos from online platforms and robotic datasets, select representative key frames, annotate global event descriptions, and apply multi-stage manual screening to ensure visual clarity, temporal consistency, content safety, and balanced domain coverage.
    }
  \label{fig:data_pipeline}
\end{figure*}


\textit{\textbf{Multi-image Understanding.}}
This capability refers to the ability of a model to integrate, compare, and reason across multiple related images, representing a crucial dimension for evaluating MLLMs. Traditional benchmarks such as MME~\cite{fu2025mme}, 
MMBench~\cite{liu2024mmbench}, and MMMU~\cite{yue2024mmmu} primarily focus on single-image question answering or description tasks. Even larger-scale benchmarks like MMIU~\cite{mmiu} offer limited coverage of cross-image reasoning. Recent benchmarks have begun to address multi-image inputs: Q-Bench~\cite{zhang2024q} evaluates perceptual comparison, Mementos~\cite{wang2024mementos}, STRIPCIPHER~\cite{wang2025beyond} and TempVS~\cite{song2025burn} extend to temporal sequences, while DEMON~\cite{li2024fine}, MANTIS-Eval~\cite{jiang2024mantis} and MIR~\cite{du2025easy} focus on multi-image instruction following. M4Bench~\cite{ye2025m4bench}, MMRB~\cite{cheng2025evaluating}, BLINK~\cite{fu2024blink}, and MuirBench~\cite{wang2024muirbench} further broaden multi-image reasoning across diverse domains.
Different from benchmarks centered on general multi-image understanding, \dataset\ reconstructs event progression from shuffled
frames and extends the evaluation across both daily-life and robotic domains.

\textit{\textbf{Visual Temporal Reasoning.}}
Visual temporal reasoning is a critical capability for models to comprehend event sequences and causal relationships, serving as an essential bridge from static perception to dynamic understanding. Existing approaches predominantly rely on video-based benchmarks such as VITATECS~\cite{li2024vitatecs}, MVBench~\cite{li2024mvbench}, SIMS-VSI~\cite{brown2025simsv}, VideoThinkBench~\cite{tong2025thinkingvideovideogeneration}, and ReXTime~\cite{chen2024rextime}, which assess temporal consistency and causal reasoning. 
TOMATO shows these benchmarks  suffer from inherent temporal biases. To mitigate motion dependency, MMRB~\cite{cheng2025evaluating} and TemporalVQA~\cite{fazli2025can} adopt image-based evaluation without motion cues, showing MLLMs still struggle with temporal and causal reasoning. Compared with video-based settings, \dataset\ removes continuous
motion cues and requires models to reconstruct temporal and causal
relations from unordered event states.

\textit{\textbf{Towards Unified Evaluation.}}
The fragmented evaluation of MLLMs, VLAs, and world models under family-specific protocols has motivated recent efforts toward cross-paradigm assessment. UniSim-Bench~\cite{ghazanfari2024towards} unifies 7 multimodal perceptual similarity tasks across 25 datasets, revealing that task-specialized models fail to generalize to unseen but related tasks. MultiNet v1.0~\cite{guruprasad2025benchmarking} evaluates both VLMs and VLAs across six capability regimes, including visual grounding, spatial reasoning, tool use, physical commonsense, multi-agent coordination, and continuous control, finding that no current model demonstrates consistent cross-domain generality. On the VLA front, vla-eval~\cite{choi2026vla} provides a unified evaluation harness decoupling model inference from 13 simulation benchmarks, enabling reproducible cross-model comparison with a standardized protocol. StarVLA~\cite{community2026starvla} further bridges VLM-based and world-model-based paradigms by accommodating both backbone types within a single modular architecture under shared benchmarks. Meanwhile, UNIVERSE~\cite{hendriksen2025adapting} adapts VLMs for fine-grained, temporally grounded evaluation of world model rollouts, addressing a gap left by conventional metrics that cannot assess action alignment or semantic consistency over time. \dataset\ complements these efforts by using temporal ordering as a
shared foundation and deriving model-family-aligned evaluation
protocols from the same event-centric data.

\begin{figure*}
  \centering
  \includegraphics[width=1.0\linewidth]{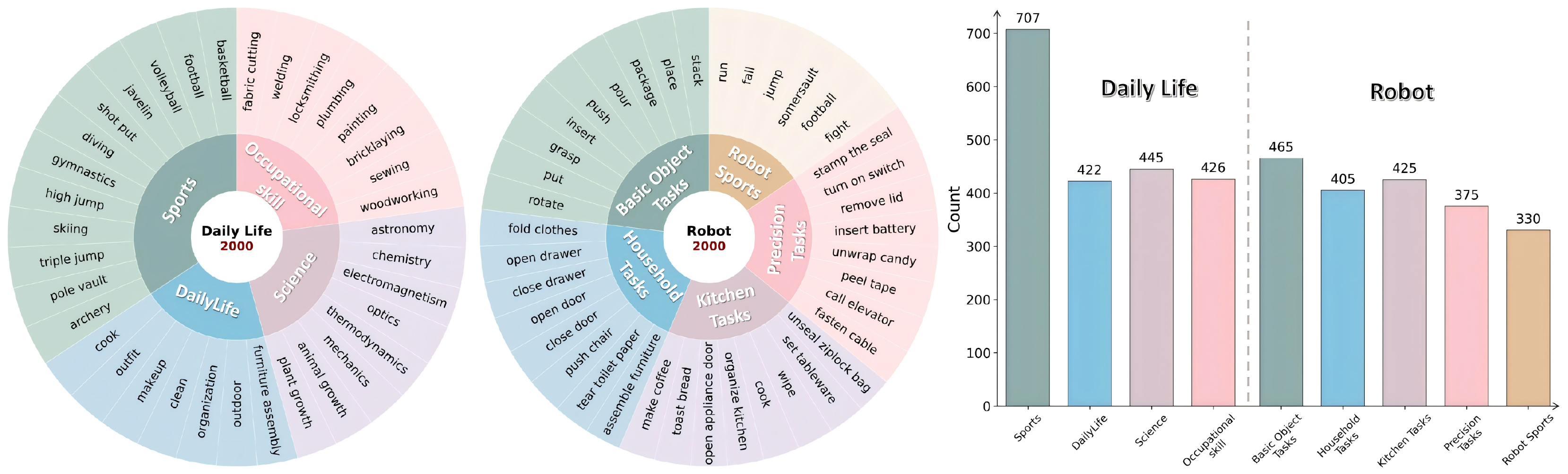}
  \caption{
\textbf{Data distribution of \dataset.}
The benchmark contains equal numbers of sequences from the \textit{Daily Life} and \textit{Robot} domains.
The left panel summarizes the category coverage of each domain, while the right panel reports the number of sequences in each category.
}
  \label{fig:composition}
\end{figure*}


\section{\dataset: A Unified Data Foundation}
\label{sec:OrderBench}

Building on the insight that temporal ordering provides a shared foundation across MLLMs, VLAs, and world models, \dataset\ establishes a unified framework for evaluating temporal and causal reasoning.
The benchmark contains 4,000 five-frame event sequences spanning two complementary domains: Daily Life and Robot.
Based on the same event data, \dataset\ supports three task-aligned evaluation protocols: multi-image temporal ordering, event progress estimation, and future-frame prediction.
Fig.~\ref{fig:data_pipeline} illustrates the data construction pipeline.

\subsection{Data Collection}

We construct a balanced dataset of 4,000 samples, evenly divided between the Daily Life and Robot domains.
Each sample consists of five representative frames selected from a complete event trajectory.
Five frames provide sufficient context for capturing multi-step state transitions while maintaining a challenging combinatorial space of $5!=120$ possible permutations.
An ablation over sequence lengths from three to seven frames shows that five frames achieve the highest normalized entropy among configurations where model performance remains meaningfully above chance, as detailed in the Supplement.

\textit{\textbf{Daily Life Domain.}}
The Daily Life subset contains 2,000 sequences covering sports, cooking, handicrafts, science demonstrations, everyday activities, and professional procedures.
These scenarios involve object-state changes, action progression, and causal relations grounded in commonsense world knowledge, providing diverse settings for evaluating general temporal understanding.

\textit{\textbf{Robot Domain.}}
The Robot subset contains 2,000 sequences collected from curated video platforms and publicly available real-world and simulated robotic datasets, including Open X-Embodiment~\cite{o2024open}, MimicGen~\cite{mandlekar2023mimicgen}, and AgiBot~\cite{bu2025agibot}.
The complete list of data sources is provided in the Supplement.
The subset covers basic object manipulation, household tasks, fine-grained kitchen skills, precision operations, and robotic sports, emphasizing embodied and goal-conditioned temporal understanding.

\subsection{Human Annotation}

To construct \dataset\ from the collected videos, we designed a human annotation pipeline that produces two components for each sample: five representative \textit{key frames} and a corresponding \textit{global description} of the event.

We recruited 17 annotators, including 10 male and 7 female college students with research experience in computer vision.
The annotation process followed three stages:
\emph{i}. \textbf{Contextual Understanding}: annotators watched the complete source video to understand the event;
\emph{ii}. \textbf{Key-frame Selection}: annotators selected five representative frames that capture the salient states and transitions of the event;
and
\emph{iii}. \textbf{Global Description Writing}: annotators summarized the event based only on the selected frames.

Global descriptions were required to accurately summarize the event and provide semantic context without explicitly revealing the frame order.
Descriptions containing direct ordering cues were revised during quality review.

\subsection{Quality Control}

Each sample was reviewed for visual clarity, description accuracy, content safety, temporal consistency, and sequence interpretability. Samples with inaccurate descriptions, insufficient visual evidence, logical inconsistencies, or unresolved temporal ambiguity were revised or discarded.

We assessed annotation consistency on a stratified subset of 222
sequences, with three sequences sampled from each of the 74
subcategories.
Four independent annotators re-sorted each sequence, yielding a mean
inter-annotator Kendall's $\tau$ of 0.79 and a mean
annotator-to-ground-truth Kendall's $\tau$ of 0.87.
These results indicate strong agreement between independent annotations and the established temporal order.
Additional details are provided in the Supplement.

\subsection{Dataset Statistics}

The \dataset\ contains 4,000 five-frame event sequences, evenly divided into Daily Life and Robot domains, as illustrated in Fig.~\ref{fig:composition}.
Each sample includes five key frames, a global description, category and subcategory labels, image paths, a shuffled frame sequence, and its corresponding ground-truth order.
All metadata are stored in a unified JSON.

\textit{\textbf{Daily Life Domain.}}
The Daily Life domain adopts a four-category taxonomy:
\emph{i}. \textbf{Sports}, covering sports training and competitive activities;
\emph{ii}. \textbf{Daily Activities}, covering interpersonal interactions and everyday activities;
\emph{iii}. \textbf{Science}, covering demonstrations of physical principles and natural phenomena;
and
\emph{iv}. \textbf{Professional Skills}, covering operational skills and technical procedures.
These categories are further divided into 35 subcategories.

\textit{\textbf{Robot Domain.}}
The Robot domain adopts a five-category taxonomy:
\emph{i}. \textbf{Basic Tasks}, including perception, grasping, and object-placement operations;
\emph{ii}. \textbf{Household Tasks}, covering routine service tasks in domestic environments;
\emph{iii}. \textbf{Kitchen Tasks}, covering manipulation and preparation tasks in kitchen settings;
\emph{iv}. \textbf{Precision Operations}, covering high-precision assembly and manipulation;
and
\emph{v}. \textbf{Robot Sports}, covering dynamic and coordinated robotic activities.
These categories are further divided into 39 subcategories.

\section{Evaluation Protocols}
\label{sec:eval_protocol}

Based on the shared event trajectories in \dataset, we derive three
task-aligned protocols for temporal and causal reasoning:
multi-image temporal ordering for MLLMs, event progress estimation
for VLAs, and future-frame prediction for world models.
Each protocol is aligned with the native capabilities of the
corresponding model family.

\subsection{Multi-Image Temporal Ordering for MLLMs}

This task evaluates MLLMs' ability to recover the order of five shuffled frames depicting different states of the event. All models receive the same frame set and permutation and output a complete ordering of the displayed image indices.
Successful reconstruction requires reasoning over object-state transitions, action continuity, and scene evolution.

We consider three conditions.
The \textbf{\textit{Image-Only}} provides only the shuffled frames and serves as the evaluation setting.
The \textbf{\textit{With Global Description }} additionally provides a semantic description of the event.
The \textbf{\textit{With Partial Ordered Block}} provides a short subsequence with known internal order as a structural cue.
All conditions retain the same sequence-reconstruction objective.

\subsection{Event Progress Estimation for VLAs}

This task evaluates temporal localization through a progress formulation.
Given a goal-conditioned task description and five shuffled images sampled
from different event stages, the model assigns each image a progress score
between 0\% and 100\%.
These scores induce a temporal ordering, which is compared with the ground-truth sequence using ranking-based metrics.

Evaluation measures the ordinal consistency of the ranking induced by the predicted progress scores.

\subsection{Future-Frame Prediction for World Models}

This task evaluates future-state anticipation by requiring a model to generate the fifth frame from four chronologically ordered frames and the corresponding global description.
The generated continuation should preserve event dynamics, object states, spatial layout, viewpoint, and visual style.
We derive a generation-oriented subset of 300 sequences from
\dataset, selected for clear visual progression and suitability for
next-frame generation.
Detailed selection criteria are provided in the Supplement.

\subsection{Metrics}

\textit{\textbf{For Temporal Ordering and Progress Estimation.}}
All ranking metrics are normalized to $[0,100]$, with higher values
indicating better temporal consistency.

\textbf{\textit{Exact Sequence Accuracy (Acc.):}}
the percentage of predictions whose complete order exactly matches
the ground truth.

\textbf{\textit{Longest Common Subsequence (L):}}
the normalized longest order-preserving subsequence shared by the
prediction and ground truth.

\textbf{\textit{Normalized Inversion Score (K):}}
pairwise ordering consistency computed as one minus the normalized number of inversions.

\textbf{\textit{Position Deviation Score(P):} } positional consistency computed as one minus the normalized total rank displacement.


\noindent\textit{\textbf{For Future-Frame Prediction.}}
We use CLIP similarity, LPIPS, and SSIM to measure semantic,
perceptual, and structural similarity between generated and
ground-truth frames, respectively. Higher CLIP similarity and SSIM and lower LPIPS indicate better
performance.

\begin{table*}
\centering

\begin{tabular}{@{}l|cccc|cccc@{}}
\hline
\multicolumn{1}{l}{\textbf{Model}} 
& \multicolumn{4}{c}{\textbf{Daily Life}} 
& \multicolumn{4}{c}{\textbf{Robot}} \\
\cmidrule(lr){2-5} \cmidrule(lr){6-9}
& Acc.$\uparrow$ & L$\uparrow$ & K$\uparrow$ & P$\uparrow$
& Acc.$\uparrow$ & L$\uparrow$ & K$\uparrow$ & P$\uparrow$\\

\hline
\multicolumn{9}{c}{\textbf{\textit{Proprietary Models}}} \\
\hline

GPT-4o & 26.26 & 74.47 & \underline{73.82} & \underline{64.92} & 6.60 & 61.07 & 56.60 & 42.45\\

GPT-5 & \textbf{36.85} & \textbf{79.18} & \textbf{79.14} & \textbf{71.62} & \textbf{21.95} & \textbf{69.72} & \textbf{65.90} & \textbf{55.99}\\

Gemini-3-Flash & 21.05 & 72.46 & 72.00 & 62.11 & 11.05 & 65.12 & \underline{61.95} & \underline{49.95}\\

Claude-4-sonnet & \underline{27.55} & 73.42 & 71.77 & 62.82 & \underline{14.60} & 64.36 & 59.71 & 48.82\\

\hline
\multicolumn{9}{c}{\textbf{\textit{Open-source Models}}} \\
\hline

Qwen3-VL-flash & 19.50 & 70.59 & 68.89 & 58.56 & 9.50 & 61.77 & 56.30 & 43.97\\

Qwen3-VL-8B-Instruct & 15.65 & 68.25 & 65.94 & 55.00 & 5.00 & 59.24 & 52.94 & 39.27\\

Qwen2.5-VL-72B-Instruct & 26.50 & \underline{75.73} & 73.38 & 62.73 & 8.00 & 63.24 & 58.53 & 43.72\\

GLM4.5V & 15.37 & 69.07 & 65.96 & 53.61 & 9.86 & \underline{66.36} &  61.77 & 46.94 \\

\hline
\end{tabular}

\caption{
\textbf{Multi-Image Temporal Ordering Results under the Image-Only Condition.}
Performance of proprietary and open-source MLLMs in reconstructing the chronological order of five shuffled frames using visual inputs only.
Best results are shown in \textbf{bold}, and second-best results are \underline{underlined}.
}
\label{tab:mllm}
\end{table*}

\begin{table*}

\centering

\begin{tabular}{@{}l|cccc|cccc@{}}
\hline
\multicolumn{1}{l}{\textbf{Model}} 
& \multicolumn{4}{c}{\textbf{Daily Life}} 
& \multicolumn{4}{c}{\textbf{Robot}}\\
\cmidrule(lr){2-5} \cmidrule(lr){6-9}
& Acc.$\uparrow$ & L$\uparrow$ & K$\uparrow$ & P$\uparrow$
& Acc.$\uparrow$ & L$\uparrow$ & K$\uparrow$ & P$\uparrow$\\
\hline

\multicolumn{9}{c}{\textbf{\textit{Multi-modality Large Language Models}}} \\
\hline

GPT‑4o & 23.70 & 73.80 & 74.14 & 64.82 & 7.95 & 63.43 & 60.84 & 47.56\\

GPT‑5 & \textbf{36.70} & \textbf{79.62 }& \textbf{80.58} & \textbf{73.20} & \textbf{27.00} & \textbf{75.93} & \textbf{76.16} & \textbf{67.41}\\

Gemini-3-Flash & 21.15 & 73.27 & 73.97 & 64.17 & \underline{11.65} & \underline{68.07} & \underline{67.15} & \underline{55.69}\\

Qwen3-VL-8B-Instruct & 8.25 & 65.37 & 63.41 & 50.62 & 2.90 & 58.96 & 53.87 & 39.04\\

Qwen2.5-VL-72B-Instruct & 15.65 & 70.14 & 69.38 & 58.60 & 4.75 & 60.84 & 57.02 & 42.62\\

GLM4.5V & 17.22 & 69.45 & 67.80 & 57.07 & 3.43 & 59.18 & 54.50 & 39.76\\

\hline
\multicolumn{9}{c}{\textbf{\textit{Vision-language Action Models}}} \\
\hline
Gemini-robotics-er-1.5-preview & \underline{30.65} & \underline{77.15} & \underline{77.58} & \underline{69.08} & 10.89 & 64.79 & 62.45 & 49.81\\

\hline
\end{tabular}

\caption{
\textbf{Event Progress Estimation Results.}
Performance of MLLMs and VLA models in preserving the chronological order of shuffled event stages through predicted progress scores.
Best results are shown in \textbf{bold}, and second-best results are \underline{underlined}.
}
\label{tab:vlm}
\end{table*}

\begin{table*}

\centering

\begin{tabular}{@{}l|cccc|cccc@{}}
\hline
\multicolumn{1}{l}{\textbf{Setting}} 
& \multicolumn{4}{c}{\textbf{Daily Life}} 
& \multicolumn{4}{c}{\textbf{Robot}} \\
\cmidrule(lr){2-5} \cmidrule(lr){6-9}
& Acc.$\uparrow$ & L$\uparrow$ & K$\uparrow$ & P$\uparrow$
& Acc.$\uparrow$ & L$\uparrow$ & K$\uparrow$ & P$\uparrow$\\
\midrule
Random & 0.80 & 55.86 &	49.54 &	33.08& 0.60 & 55.92 & 50.01 & 33.39 \\
Human & 70.72 & 90.86 & 90.98 & 87.66& 74.79 & 92.54 & 92.93 & 90.16\\
\hline
\multicolumn{9}{c}{\textbf{\textit{Complementary Context}}} \\
\hline
Image-only & 8.25 & 64.91 & 62.37 & 49.09& 1.95 & 56.63 & 50.82 & 34.98 \\
Global Description & 12.45 & 67.35 & 65.12 & 53.12 & 4.25 & 59.65 & 55.10 & 40.32 \\
Partial Ordered Block & 13.25 & \textbf{69.95} & \textbf{68.66} & \textbf{55.95} &  \underline{5.85} & \textbf{63.05} & \textbf{59.40} & \underline{43.65} \\
\hline
\multicolumn{9}{c}{\textbf{\textit{Reasoning Design}}} \\
\hline
Cross-Image Comparison & 10.90 & 65.55 & 63.77 & 51.17 & 2.90 & 58.05 & 52.91 & 37.18 \\
Pairwise Relational Modeling & \underline{13.90} & \underline{68.53} & \underline{66.82} & \underline{55.27} & 4.65 & 59.89 & 55.41 & 40.73 \\
Backward Consistency Reasoning & 12.81 & 67.08 & 65.00 & 53.30& 3.45 & 58.84 & 53.21 & 38.61\\
Self-Verification & 8.41 & 65.53 & 63.62 & 50.58 & 2.95 & 59.49 & 54.11 & 38.79 \\
Visual Prompting & 12.90 & 67.43 & 65.31 & 53.33 & 4.05 & 59.68 & 54.93 & 40.16 \\
Experience-Guided Reasoning & 13.75 & 67.83 & 66.03 & 54.37  & 4.45 & 60.61 & 55.63 & 40.97 \\
Integrated Reasoning & 1.41 & 56.24 & 50.42 & 33.75 & 5.00 & 60.81 & \underline{56.11} & 41.73 \\
SFT & \textbf{22.27} & 65.55 & 60.62 & 51.69 & \textbf{18.78} & \underline{61.39} & 54.43 & \textbf{44.83}\\
\hline
\end{tabular}

\caption{
\textbf{Temporal Reasoning Strategy Analysis.}
Performance of contextual augmentation, prompt-based reasoning, and
supervised fine-tuning on the temporal ordering task using
Qwen2.5-VL-7B-Instruct across the Daily Life and Robot domains.
Random and Human are included as reference bounds, with Human
performance evaluated on a stratified subset.
Excluding these reference rows, best results are shown in
\textbf{bold}, and second-best results are \underline{underlined}.
}

\label{tab:method}
\end{table*}
\begin{table*}

\centering

\begin{tabular}{@{}lccccccc@{}}
\hline
\multicolumn{1}{l}{\textbf{Model}} &
\bf Generation Model Size &
\multicolumn{3}{c}{\textbf{Robot}} & 
\multicolumn{3}{c}{\textbf{Daily Life}} \\ 
\cmidrule(lr){3-5} \cmidrule(lr){6-8}
& & \textbf{CLIP}$\uparrow$ & \textbf{LPIPS}$\downarrow$ & \textbf{SSIM}$\uparrow$ 
 & \textbf{CLIP}$\uparrow$ & \textbf{LPIPS}$\downarrow$ & \textbf{SSIM}$\uparrow$ \\
\hline
\multicolumn{8}{c}{\textbf{\textit{Multi-modality Large Language Models}}} \\
\hline
GPT-4o
+ Wan2.5-T2I & NA& 0.6626 & 0.5478 & 0.0667 & 0.7238 & 0.5686 & 0.0893\\

\hline
\multicolumn{8}{c}{\textbf{\textit{World Models}}} \\
\hline

Emu3.5 & 34B& \textbf{0.8783} & \textbf{0.4582} &\textbf{ 0.4077} &\textbf{ 0.8628} & \textbf{0.4733} & \textbf{0.4544} \\
\hline
\end{tabular}

\caption{
\textbf{Future-Frame Prediction Results.}
Comparison between the world model Emu3.5 and the language-mediated GPT-4o+Wan2.5-T2I pipeline for generating the fifth frame from four chronologically ordered frames and the corresponding global description.
Best results are shown in \textbf{bold}.
}
\label{tab:world_model}
\end{table*}

\section{Experiments}
\label{sec:experiments}

\subsection{Experimental Setup}

\textbf{Benchmark Evaluation.}
We evaluate representative proprietary and open-source models under
zero-shot settings.
Within each protocol, all compared models receive the same evaluation
samples, input ordering, and task instructions.
For the two ordering-based protocols, we use a fixed shuffle assignment,
deterministic decoding, and one inference run per sample.
The main Multi-Image Temporal Ordering results are reported under the
\textit{Image-Only Condition}.

For \textit{Multi-Image Temporal Ordering}, we evaluate GPT-5
~\cite{singh2025openai}, GPT-4o~\cite{gpt4o},
Gemini-3-Flash\cite{gemini3flash}, Claude-4-Sonnet~\cite{claude4},
Qwen2.5-VL-72B-Instruct~\cite{qwen2.5vl},
Qwen3-VL-8B-Instruct, Qwen3-VL-Flash
~\cite{bai2025qwen3vltechnicalreport}, and
GLM-4.5V~\cite{GLM-4.5V}.
For \textit{Event Progress Estimation}, we additionally include
Gemini-Robotics-ER-1.5-Preview~\cite{abdolmaleki2025gemini}.
For \textit{Future-Frame Prediction}, we compare Emu3.5
~\cite{cui2025emu3} with the language-mediated
GPT-4o+Wan2.5-T2I pipeline~\cite{wan25t2i}.
Both systems receive the same four ordered frames and global
description, generate one image per sample, and use the same output
resolution.
GPT-4o first predicts a detailed description of the next state, which
is subsequently rendered by Wan2.5-T2I.

\textbf{Strategy Evaluation.}
We examine contextual augmentation, prompt-based reasoning, and
supervised fine-tuning on Qwen2.5-VL-7B-Instruct.
The model is fine-tuned on an independently collected corpus containing
no source videos shared with \dataset, and no \dataset\ sample is used
during training.
The fine-tuned model is evaluated under the
\textit{Global Description Condition}.
Training data statistics and implementation details are provided in
the Supplement.

\subsection{Main Results}

\textit{\textbf{Multi-Image Temporal Ordering.}}
Table~\ref{tab:mllm} reports the results under the
\textit{Image-Only Condition}.
GPT-5 leads all evaluated models across both domains, yet its Exact
Sequence Accuracy remains below 37\% on Daily Life and 22\% on Robot.
The considerably higher partial-order scores show that models often
recover local temporal relations while failing to assemble a fully
correct event sequence.
A consistent domain gap appears across the evaluated models and
metrics, with Robot events presenting greater difficulty than Daily
Life events.
Among open-source models, Qwen2.5-VL-72B-Instruct performs strongest
on Daily Life, whereas GLM-4.5V leads across the Robot metrics.
The domain-dependent ranking highlights the challenge of generalizing
temporal reconstruction across daily and embodied scenarios.

\textit{\textbf{Event Progress Estimation.}}
As shown in Table~\ref{tab:vlm}, GPT-5 achieves the strongest ordinal
consistency across both domains.
Gemini-Robotics-ER-1.5-Preview ranks second on Daily Life, potentially
benefiting from exposure to robotic data and progress annotations.
However, Gemini-3-Flash performs better on Robot, showing that such
specialization does not ensure uniformly stronger event-stage ordering.
Overall, models recover partial progress relations more reliably than
the complete ordering induced by their predicted scores.

\textit{\textbf{Future-Frame Prediction.}}
Table~\ref{tab:world_model} compares Emu3.5 with the
GPT-4o+Wan2.5-T2I pipeline.
Emu3.5 performs better across all evaluated automatic metrics in both
domains, indicating stronger semantic, perceptual, and structural
continuity in the generated future states.

\subsection{Temporal Reasoning Strategy Analysis}
\label{sec:strategy_analysis}

Table~\ref{tab:method} evaluates multiple approaches for eliciting or
improving temporal reasoning.
Random and Human results are included as reference bounds.

\textit{\textbf{Complementary Context.}}
The \textit{Global Description Condition} consistently improves all
metrics over the \textit{Image-Only Condition}, demonstrating the
value of event-level semantic context.
The \textit{Partial Ordered Block Condition} achieves the strongest
contextual results in both domains.
Its gains across exact and partial-order metrics show that a known
local order provides an effective structural anchor for recovering the
complete sequence.

\textit{\textbf{Reasoning Design.}}
Explicit inter-image reasoning generally provides more reliable
improvements than iterative self-refinement.
\textit{Pairwise Relational Modeling} achieves the strongest Daily
Life accuracy among the prompting strategies, while
\textit{Experience-Guided Reasoning} provides consistent gains across
both domains.
\textit{Cross-Image Comparison}, \textit{Backward Consistency
Reasoning}, and \textit{Visual Prompting} produce moderate
improvements, whereas \textit{Self-Verification} has a limited effect
on exact sequence recovery.
\textit{Integrated Reasoning} exhibits pronounced cross-domain
variation, suggesting that combining multiple reasoning instructions
may introduce competing decision signals.

\textit{\textbf{Supervised Fine-Tuning.}}
Under the same \textit{Global Description Condition}, SFT produces the
largest increase in Exact Sequence Accuracy in both domains,
particularly on Robot.
Its effects on the partial-order metrics vary across domains, showing
that improvements in complete-sequence decisions and local ordering
consistency are not necessarily identical.
Because the training corpus shares no source videos with \dataset,
the results demonstrate transfer across independently collected event
sources.

Overall, structured semantic context, local ordering constraints, and explicit relational decomposition provide modest improvements under training-free settings, while supervised adaptation yields clearer
gains in complete-sequence recovery.

\subsection{Failure Case Analysis}
To better understand the limitations of current models, we analyze representative failure cases.
First, models may violate physical or prerequisite constraints, such as confusing plant growth stages or reversing actions like jumping and landing.
Second, visually similar adjacent states often lead to fine-grained temporal confusion.
Third, scientific and procedural events expose weaknesses in domain-specific knowledge, especially for irreversible transitions.
Finally, some predictions place an effect before its cause, resulting in causal-order inversions.
Together, these cases highlight persistent limitations in fine-grained temporal perception, process understanding, and causal dependency modeling across diverse real-world event sequences.

\section{Conclusion}
In this work, we introduced \dataset, a unified benchmark for evaluating fine-grained temporal reasoning over causally structured events across multimodal large language models, world models, and vision--language--action systems.
By formulating frame re-ranking, progress estimation, and future-frame prediction within a single framework, \dataset\ bridges perception, prediction, and embodiment under consistent evaluation principles.
Extensive experiments reveal that even advanced models still struggle with temporal ordering and reasoning over event dependencies, highlighting a fundamental gap between static perception and dynamic understanding.
We hope that \dataset\ will serve as a foundation for developing more temporally aware and causally grounded multimodal and embodied AI models.
\section{Acknowledgments}
This work was supported in part by the National Natural Science Foundation of China under Grants 62606493 and 62502544, and in part by the Basic Research Program of Shanxi Province Science and Technology under Grant 202403021222152.

\bibliography{aaai2027}

\appendix





\appendix
\twocolumn[
\begin{center}
{\Large\bfseries Supplementary Material\par}
\end{center}
]

\section{Dataset Details}

\subsection{Data Sources}

\textit{\textbf{Daily Life Domain.}}
All source videos in the Daily Life domain were collected
exclusively from Bilibili and YouTube.

\noindent\textit{\textbf{Robot Domain.}}
Videos in the Robot domain were obtained from two types of sources: online video platforms, including Bilibili and YouTube, and existing robotic operation datasets covering both real-world and simulated environments. Details of these datasets are summarized in Table~\ref{tab:robotics_datasets}.

\subsection{Data Release, Privacy, and Usage}

To respect the ownership of the original content, the released benchmark includes processed key frames and annotations, but does not redistribute the original source videos. For samples collected from online video platforms, the corresponding source video URLs are provided. For samples derived from existing robotic datasets, the source dataset names are provided. Copyright and ownership of the original videos and datasets remain with their respective content creators and dataset providers.

Before the processed frames are released in \dataset\ or presented in the paper, visible human faces are blurred, while watermarks and other personal  identifiers are masked to reduce privacy risks. The processed frames and annotations in \dataset\ are released exclusively for academic research and other non-commercial purposes. Commercial use is not permitted. Users are also required to comply with the terms of use and licensing conditions of the original video platforms and source datasets.

\subsection{Human Annotation Guidelines}

Annotators shall construct a five-frame image sequence from each video and provide an accurate overall description according to the following guidelines:

\begin{itemize}
    \item \textbf{Unambiguous sequence.} The selected frames should be ordered clearly, so that their temporal progression is evident and cannot be misinterpreted.
    \item \textbf{Meaningful transitions.} Consecutive frames should reflect noticeable changes in action, motion, or object state, ensuring the sequence conveys a coherent progression.
    \item \textbf{Frame quality.} Only select frames that are visually clear and free from severe occlusions or other artifacts that could hinder interpretation.
    \item \textbf{Description accuracy.} The textual description must accurately reflect the event or action represented without ambiguity.
\end{itemize}

\subsection{Frame Count Ablation}

\begin{table}[!b]
\centering
\caption{Frame count ablation. $n!$ denotes the number of
possible orderings. Lift indicates how many times model
accuracy exceeds random chance. $H_{\mathrm{norm}}$ denotes Shannon entropy normalized by $\log_2 20$, the maximum entropy over 20 bins.}
\label{tab:frame_ablation}
\begin{tabular}{@{}cccccc@{}}
\toprule
Frames & $n!$ & Random& Model Acc. & Lift &
$H_{\text{norm}}$ \\
\midrule
3 & 6 & 16.67 & 22.20 & 1.3$\times$ & 0.4499 \\
4 & 24 & 4.17 & 8.00 & 1.9$\times$ & 0.7342 \\
\textbf{5} & \textbf{120} & \textbf{0.83} &
\textbf{2.60} & \textbf{3.1$\times$} & \textbf{0.8626} \\
6 & 720 & 0.14 & 0.20 & 1.4$\times$ & 0.8573 \\
7 & 5040 & 0.02 & 0.00 & 0.0$\times$ & 0.8455 \\
\bottomrule
\end{tabular}
\end{table}

\begin{table*}
\centering
\caption{Robotics-related datasets used in the Robot domain.}
\label{tab:robotics_datasets}
\begin{tabular}{ll}
\hline
\textbf{Dataset Name} & \textbf{Dataset Name (cont.)} \\
\midrule
AgiBot & G1\_ToastedBread\_Dataset \\
Berkeley Autolab UR5 & Dobb·E \\
Berkeley Cable Routing & MimicGen \\
Columbia PushT Dataset & MobileALOHA \\
FurnitureBench & NYU VINN \\
G1\_BlockStacking\_Dataset & RoboCasa \\
G1\_CameraPackaging\_Dataset & Stanford HYDRA \\
G1\_DualArmGrasping\_Dataset & Tokyo PR2 Fridge Opening \\
G1\_MountCamera\_Dataset & TOTO Benchmark \\
G1\_ObjectPlacement\_Dataset & Z1\_DualArm\_FoldClothes\_Dataset \\
G1\_Pouring\_Dataset & Z1\_DualArm\_PourCoffee\_Dataset \\
Z1\_StackBox\_Dataset & Z1\_DualArmStackBox\_Dataset \\
G1\_MountCameraRedGripper\_Dataset  & \\
\hline
\end{tabular}
\end{table*}
\begin{table*}[t]
\centering
\caption{Field Description of JSON Data}
\label{tab:json_structure}
\begin{tabular}{@{}llc@{}}
\hline
\textbf{Field}  & \textbf{Definition} & \textbf{Required}\\
\hline
\textit{id} & Unique identifier for the data sample  & Yes \\
\textit{type} & Primary category & Yes\\
\textit{subtype} & Fine-grained subcategory & Yes\\
\textit{global\_annotation} & Text description of the entire image sequence  & Yes\\
\textit{image\_paths} & File path list of the main view with the most complete scene information & Yes\\
\textit{image\_paths\_left} & File path list of the view from the left side& Opt \\
\textit{image\_paths\_right} & File path list of the view from the right side & Opt\\
\textit{image\_paths\_other} & File path list of the view from the other side & Opt\\
\textit{selected\_images} & File path list of selected images integrating multi-view information for sorting & Yes\\
\textit{shuffled\_images}& File path list of shuffled selected images& Yes \\
\textit{order} & Original correct index sequence for shuffled selected images & Yes\\
\textit{block\_images} & File path list of partially ordered sub-block images & Opt \\
\hline
\end{tabular}
\end{table*}

\label{app:frame_ablation}

To determine the optimal sequence length, we conducted an ablation study over frame counts from 3 to 7 using
Qwen2.5-VL-7B-Instruct on 500 samples. We jointly consider two criteria: information entropy, which reflects how uniformly model scores are distributed and thus how well the benchmark discriminates among models; and above-chance performance, which ensures that the task remains solvable rather than degenerating into random guessing.

For a given frame count $n$, let
$\{s_i^{(n)}\}_{i=1}^{M}$ denote the sample-level ordering scores produced by the model, where $M=500$. We divide the score range into $B=20$ equal-width bins. Let $c_b^{(n)}$ denote the number of samples assigned to the $b$-th bin and define
\begin{equation}
p_b^{(n)} = \frac{c_b^{(n)}}{M}.
\end{equation}
The Shannon entropy of the resulting score  distribution is defined as
\begin{equation}
H^{(n)}
=
-\sum_{b=1}^{B}
p_b^{(n)} \log_2 p_b^{(n)},
\label{eq:frame_entropy}
\end{equation}
where $0\log_2 0$ is defined as zero. To enable comparison across settings, we normalize the entropy by its maximum possible value, $\log_2 B$, as
\begin{equation}
H_{\mathrm{norm}}^{(n)}
=
\frac{H^{(n)}}{\log_2 B},
\qquad B=20.
\label{eq:normalized_frame_entropy}
\end{equation}
Therefore, $H_{\mathrm{norm}}^{(n)}\in[0,1]$, with a larger value indicating a more evenly distributed set of sample-level scores.

Table~\ref{tab:frame_ablation} summarizes the key results. Three-frame sequences are relatively easy, but their limited combinatorial space concentrates predictions into a small number of score bins,  resulting in low entropy. Six- and seven-frame sequences retain relatively high entropy, but model accuracy drops to near or below the chance level,
making these settings less informative. Five-frame sequences achieve the highest normalized entropy of 0.8626 while maintaining a meaningful above-chance lift of $3.1\times$, representing the best trade-off between task difficulty and evaluation informativeness.

The marginal difficulty analysis further supports this choice. The transition from 4 to 5 frames introduces a moderate accuracy drop of 5.4 percentage points and an increase of approximately 0.55 bits in the unnormalized Shannon entropy $H$, while the transition from 5 to 6 frames yields diminishing entropy returns, with $H$ decreasing by approximately 0.02 bits, alongside a sharp decline in model performance
that pushes accuracy to near-chance levels. We therefore adopt five frames as the standard sequence length for \dataset.

\subsection{Annotation Consistency}
\label{app:annotation_consistency}

To assess whether the temporal orderings in \dataset\ are largely consistent and reproducible, we evaluated annotation agreement on a stratified random subset of 222 sequences, with three sequences sampled from each of the 74 subcategories. Four independent annotators, distinct from the original annotation team, re-sorted each sequence without access to the ground-truth ordering.

Table~\ref{tab:annotator_agreement} reports the annotation agreement measured by Kendall's $\tau$. The first four rows show the agreement between each annotator and the ground truth. The mean pairwise inter-annotator $\tau$ is 0.7917, and the mean annotator-vs-ground-truth $\tau$ is 0.8678, indicating strong overall agreement. Annotators B and C achieve particularly high consistency with the ground truth
($\tau>0.92$), whereas Annotator D exhibits relatively lower agreement ($\tau=0.7506$). Overall, these results suggest that most established orderings reflect consistent temporal structure rather than purely subjective interpretation.

\begin{table}
\centering
\caption{Annotation agreement measured by Kendall's
$\tau$. The first four rows report each annotator's agreement with the ground truth. The final two rows report the mean pairwise inter-annotator agreement and the mean agreement between annotators and the ground truth, respectively.}
\label{tab:annotator_agreement}
\begin{tabular}{@{}lc@{}}
\toprule
Annotator & Kendall's $\tau$ vs.\ GT \\
\midrule
A & 0.8424 \\
B & 0.9228 \\
C & 0.9555 \\
D & 0.7506 \\
\midrule
Mean pairwise inter-annotator & 0.7917 \\
Mean annotator vs.\ GT & 0.8678 \\
\bottomrule
\end{tabular}
\end{table}




\subsection{Data Structure Description}
This section specifies our data format, explaining each field in the JSON structure and providing a sample.

The detailed descriptions of the JSON fields are provided in Table~\ref{tab:json_structure}.

The complete raw data sample is shown below:
\begin{verbatim}
 {
    "id": "VideoRank_0001",
    "video_id":"https://www.youtube.com
    /channel/UC_zgOsTPdML6tol9hLYh4fQ",
    "type": "Sports",
    "subtype": "basketball",
    "global_annotation": "The man in 
     the blue jersey jumps up to
     dunk the ball into the hoop.",
    "image_paths": [
      "VideoRank_0001/frame_0001.jpg",
      "VideoRank_0001/frame_0002.jpg",
      "VideoRank_0001/frame_0003.jpg",
      "VideoRank_0001/frame_0004.jpg",
      "VideoRank_0001/frame_0005.jpg"
    ],
    "image_paths_left": [],
    "image_paths_right": [],
    "image_paths_other": []
  }
\end{verbatim}

The complete shuffled data sample is shown below:
\begin{verbatim}
{
    "id": "VideoRank_0001",
    "type": "Sports",
    "subtype": "basketball",
    "global_annotation": "The man in the
     blue jersey jumps up to
     dunk the ball into the hoop.",
    "selected_images": [
      "VideoRank_0001/frame_0001.jpg",
      "VideoRank_0001/frame_0002.jpg",
      "VideoRank_0001/frame_0003.jpg",
      "VideoRank_0001/frame_0004.jpg",
      "VideoRank_0001/frame_0005.jpg"
    ],
    "shuffled_images": [
      "VideoRank_0001/frame_0005.jpg",
      "VideoRank_0001/frame_0004.jpg",
      "VideoRank_0001/frame_0001.jpg",
      "VideoRank_0001/frame_0002.jpg",
      "VideoRank_0001/frame_0003.jpg"
    ],
    "order": [3,4,5,2,1],
    "block_images": [
      "VideoRank_0001/frame_0003.jpg",
      "VideoRank_0001/frame_0004.jpg"
    ]
}
\end{verbatim}
\begin{table*}[t]
    \centering
    \caption{Human Performance on Multi-Image Temporal Ordering (With Global Description Condition)}
    \label{tab:human_performance_tasks_1_2}
        \begin{tabular}{lcccccccc}
        \hline
            \multicolumn{1}{l}{\textbf{Setting}} 
        & \multicolumn{4}{c}{\textbf{Daily Life}} 
        & \multicolumn{4}{c}{\textbf{Robot}} \\
        \cmidrule(lr){2-5} \cmidrule(lr){6-9}
        & Acc.$\uparrow$ & L$\uparrow$ & K$\uparrow$ & P$\uparrow$
        & Acc.$\uparrow$ & L$\uparrow$ & K$\uparrow$ & P$\uparrow$\\
        \hline
        Human & 70.72 & 90.86 & 90.98 & 87.66& 74.79 & 92.54 & 92.93 & 90.16 \\
        GPT-4o & 28.20 & 75.97 & 76.61 & 68.19 & 8.45 & 63.94 & 61.29 & 48.00 \\
            \hline
        \end{tabular}
\end{table*}
\begin{table*}[t]
    \centering
    \caption{Human Performance on Multi-Image Temporal Ordering (With Partial Ordered Block Condition)}
    \label{tab:human_performance_tasks_1_3}
        \begin{tabular}{lcccccccccc}
            \hline
            \multicolumn{1}{l}{\textbf{Setting}} 
& \multicolumn{4}{c}{\textbf{Daily Life}} 
& \multicolumn{4}{c}{\textbf{Robot}} \\
\cmidrule(lr){2-5} \cmidrule(lr){6-9}
& Acc.$\uparrow$ & L$\uparrow$ & K$\uparrow$ & P$\uparrow$
& Acc.$\uparrow$ & L$\uparrow$ & K$\uparrow$ & P$\uparrow$\\
\hline
Human & 85.96 & 95.72 & 95.64 & 93.85 & 83.62
 & 94.96 & 95.18 & 93.36\\
Gemini-2.5-Flash & 37.25 & 81.08 & 80.29 & 71.71& 14.16 & 67.76 & 63.40 & 49.88\\
            \hline
        \end{tabular}

\end{table*}


\subsection{Human Performance}
To establish a human reference for benchmark difficulty and better contextualize model performance, we evaluated human performance on a stratified subset of the benchmark. Given the impracticality of manually evaluating the entire benchmark, we sampled three sequences from each of the 74 subcategories across the Daily Life and Robot domains, yielding 222 sequences in total. Five undergraduate evaluators were recruited to perform the task. Each evaluator received detailed instructions and completed a brief practice session before the formal evaluation.

The resulting human performance on these subsets, presented in Table~\ref{tab:human_performance_tasks_1_2} and Table~\ref{tab:human_performance_tasks_1_3}, provides a reference for the benchmark, revealing a substantial performance gap between models and humans.

\subsection{Evaluation Metrics}

The following provides detailed definitions of the evaluation metrics used in our experiments.

\begin{itemize}

\item \textbf{Exact Sequence Accuracy (Acc.).}
This metric measures strict sequence-level correctness, where a prediction is considered correct only if the predicted order exactly matches the ground-truth order. It evaluates whether the model can recover the complete temporal permutation without any error. The metric is binary at the sample level
and is reported as a percentage over the dataset.

\item \textbf{Longest Common Subsequence Score (L).}
This metric evaluates partial ordering consistency by computing the length of the longest subsequence shared by the predicted and ground-truth sequences while preserving relative order. It reflects how much of the correct temporal structure is maintained even when the full sequence is not perfectly recovered. Let $\ell$ denote the length of the longest common subsequence. For sequences of length $N=5$, the normalized score is defined as
\begin{equation}
L = \frac{\ell}{5} \times 100,
\label{eq:lcs}
\end{equation}
where $\ell \in [0,5]$.

\item \textbf{Normalized Inversion Score (K).}
This metric quantifies global ranking errors by counting the number of pairwise inversions in the predicted sequence relative to the ground truth. An inversion occurs when a pair of elements appears in the incorrect relative order. It directly measures
the degree of discordance between the two rankings. Let $I$ denote the number of inversions. For $N=5$, the number of possible pairs is $\binom{5}{2}=10$, and the normalized score is defined as
\begin{equation}
K = \left(1 - \frac{I}{10}\right) \times 100,
\label{eq:inversion}
\end{equation}
where $I \in [0,10]$.

\item \textbf{Position Deviation Score (P).}
This metric measures the overall positional displacement of elements between the predicted and ground-truth rankings. It computes the total absolute difference in rank positions across all elements, thereby capturing the magnitude of ordering errors. Let $\hat{p}_i$ and $p_i$ denote the predicted and
ground-truth positions of element $i$, respectively. The normalized score is defined as
\begin{equation}
P =
100 \left(
1 - \frac{1}{12}
\sum_{i=1}^{5}
|\hat{p}_i - p_i|
\right),
\label{eq:position}
\end{equation}
where $12$ is the maximum possible total positional deviation for sequences of length five.

\end{itemize}

\subsection{Additional Data Visualizations}

To provide a more detailed overview of the dataset, we include additional visualizations from both the Daily Life and Robot domains.

\begin{figure*}
  \centering
  \includegraphics[height=0.85\textheight,width=1.0\linewidth]{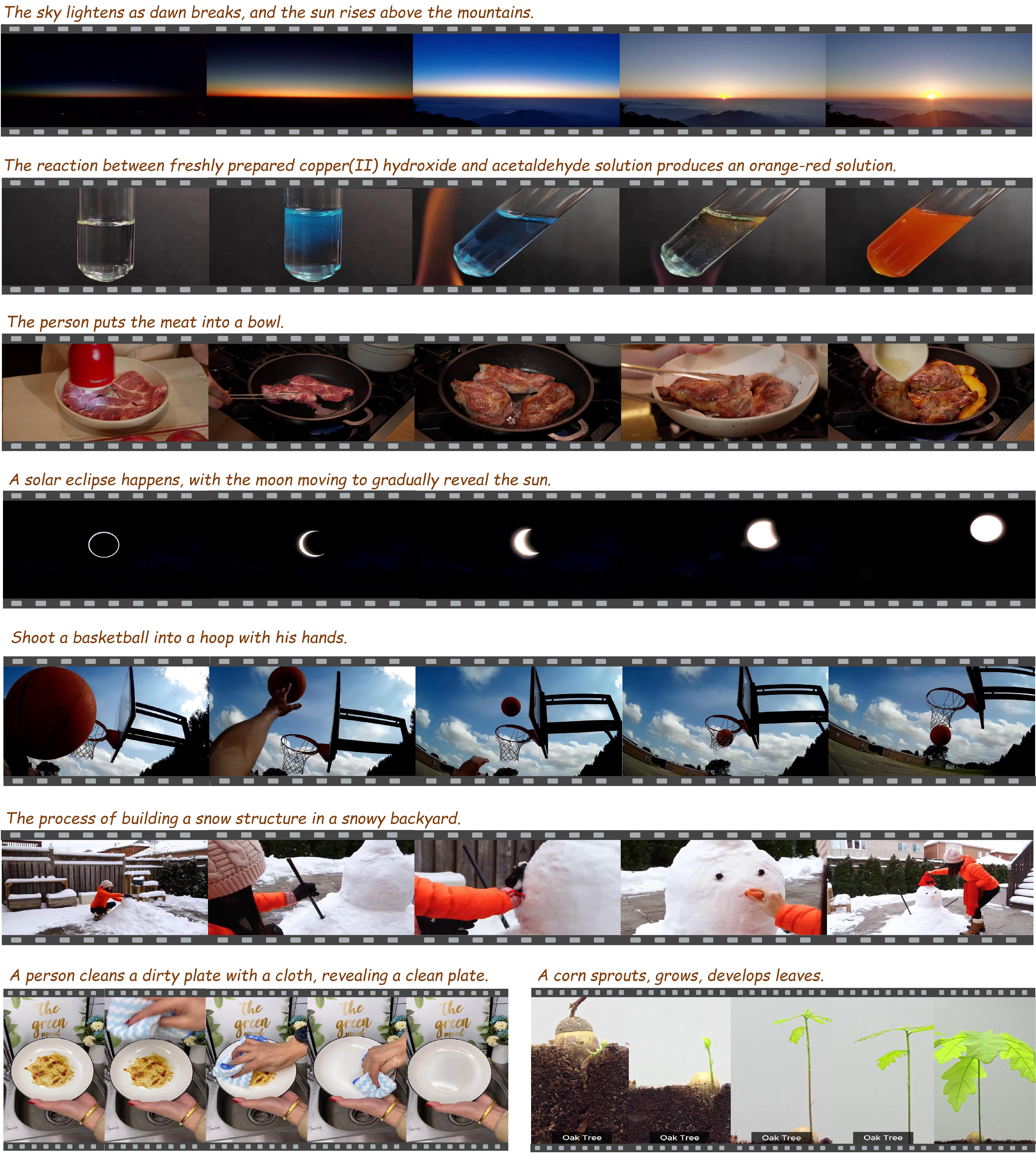}
  \caption{Some examples from the daily life portion of the dataset.}
  \label{fig:some_daily_examples}
\end{figure*}

\begin{figure*}
  \centering
  \includegraphics[height=0.85\textheight,width=1.0\linewidth]{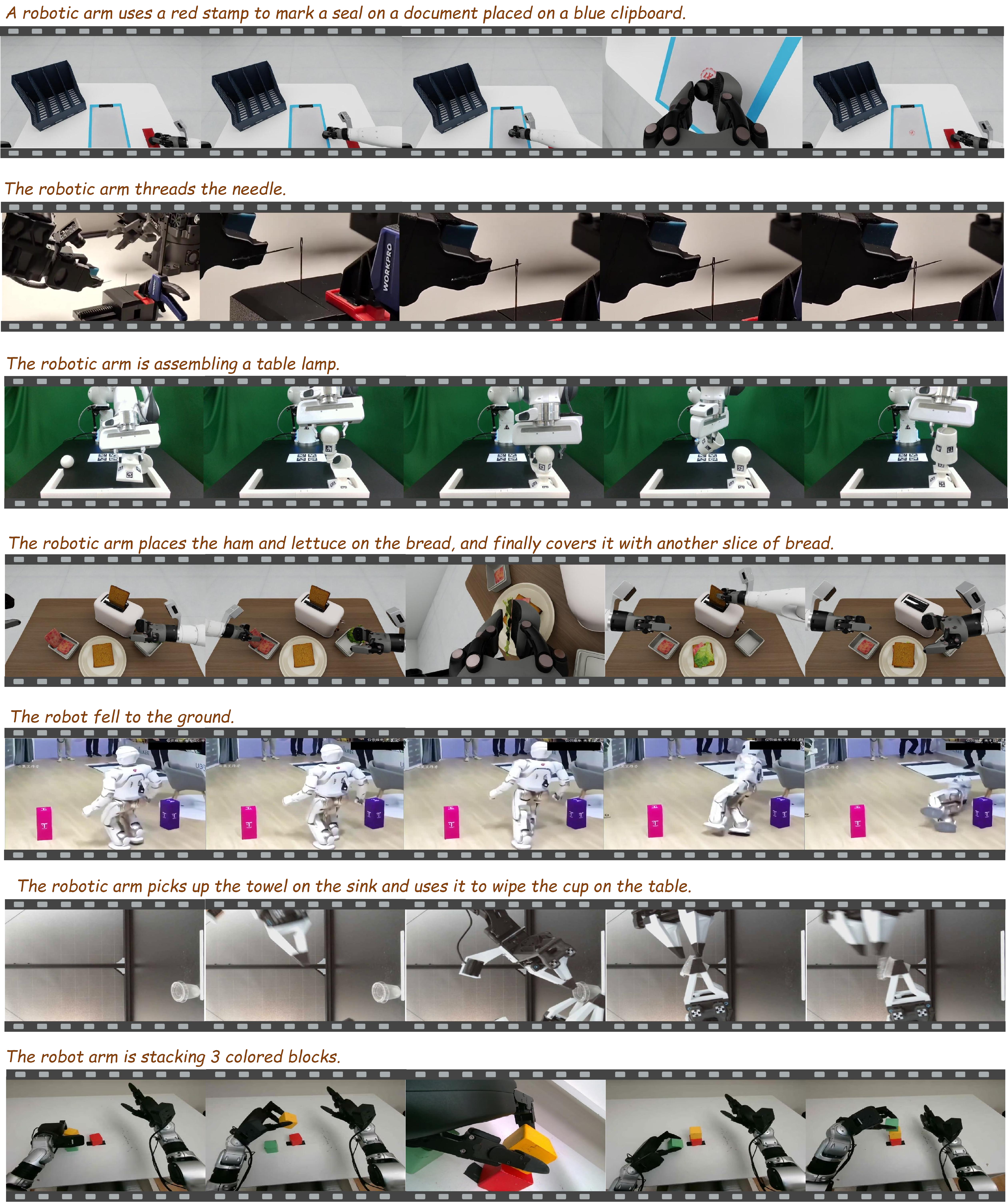}
  \caption{Some examples from the robotic portion of the dataset.}
  \label{fig:some_robot_examples}
\end{figure*}

Figure~\ref{fig:some_daily_examples} presents representative samples from the Daily Life domain, illustrating the diversity of everyday activities. Figure~\ref{fig:some_robot_examples} presents representative samples from the Robot domain, including observations from multiple viewpoints, tasks across diverse scenarios, and various manipulation settings.


\section{Further Analysis of Experimental Results}
\label{sec:further_analysis}
\subsection{Details of the Experimental Results}
This subsection systematically presents fine-grained
quantitative results for different models on the temporal reasoning tasks, providing empirical evidence for the subsequent analysis.

Figure~\ref{fig:daily_exp1} and Figure~\ref{fig:robot_exp1} present the subcategory-level results of GPT-4o, Gemini-2.5-Flash, GLM-4.5V, and Qwen2.5-VL-72B on the Multi-Image Temporal Ordering task under the Partial Ordered Block condition in the Daily Life and Robot domains, respectively. Figure~\ref{fig:daily_exp2} and Figure~\ref{fig:robot_exp2} show the performance of GPT-4o, Gemini-2.5-Flash, GLM-4.5V, and Gemini-robotics-er-1.5-preview on the Event Progress Estimation task across different subcategories in the Daily Life and Robot domains. 
Figures~\ref{fig:daily_exp3} and~\ref{fig:robot_exp3} compare the subcategory-level performance of Qwen3-VL-8B across the Image-Only, Global Description, Partial Ordered Block, Pairwise Relational Modeling, and Experience-Guided
Reasoning settings in the Daily Life and Robot domains,
respectively.


\subsection{Failure Cases}
To gain deeper insights into the typical failure patterns of the models across different tasks, this section provides a qualitative analysis of model errors through visualized case studies. Figure~\ref{fig:task1_false_case} presents representative model failures on the Multi-Image Temporal Ordering task, while Figure~\ref{fig:task2_false_case} further illustrates typical errors made by each model in the event progression estimation task. 

\subsection{Analysis}
\label{sec:analysis}
\begin{figure*}
  \centering
\includegraphics[height=0.9\textheight,width=.85\linewidth]{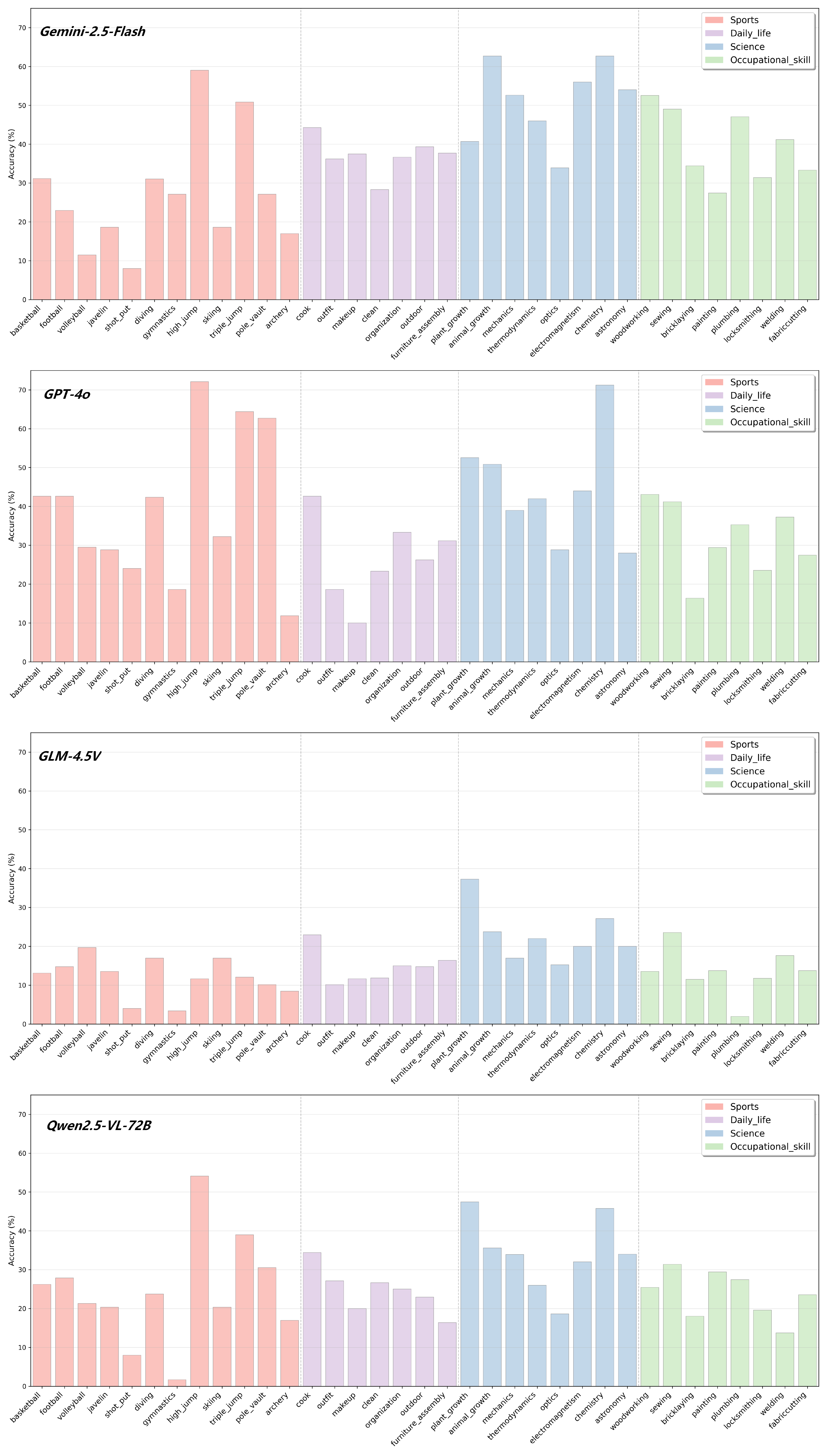}
  \caption{Per-subtype accuracy of GPT-4o, Gemini-2.5-Flash, GLM-4.5V, and Qwen2.5-VL-72B on the Multi-Image Temporal Ordering (with Partial Ordered Block) task in the Daily Life domain.}
  \label{fig:daily_exp1}
\end{figure*}

\begin{figure*}
  \centering
\includegraphics[height=0.9\textheight,width=.85\linewidth]{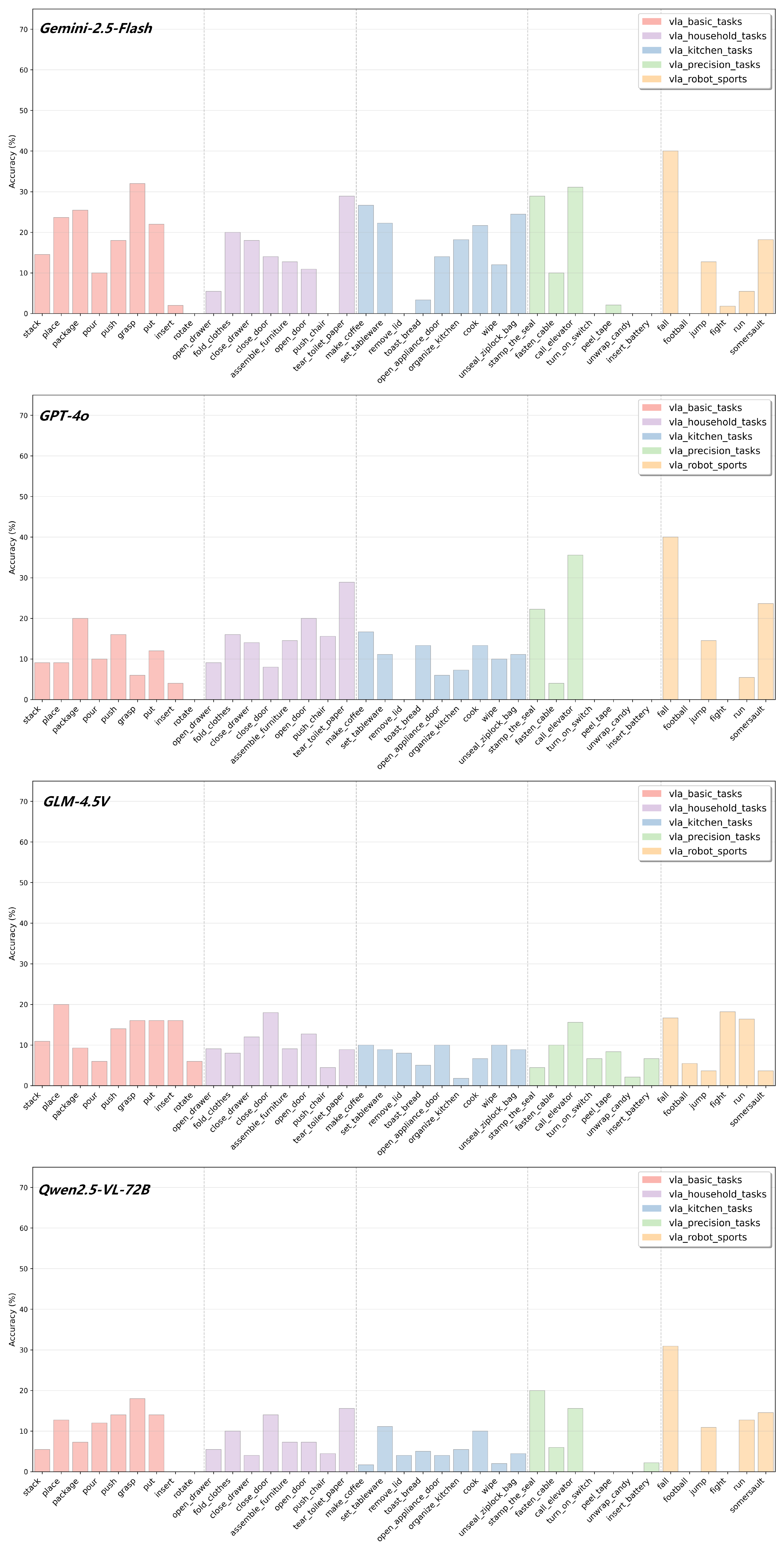}
  \caption{Per-subtype accuracy of GPT-4o, Gemini-2.5-Flash, GLM-4.5V, and Qwen2.5-VL-72B on the Multi-Image Temporal Ordering (with Partial Ordered Block) task in the Robot domain.}
  \label{fig:robot_exp1}
\end{figure*}

\begin{figure*}
  \centering
\includegraphics[height=0.9\textheight,width=.85\linewidth]{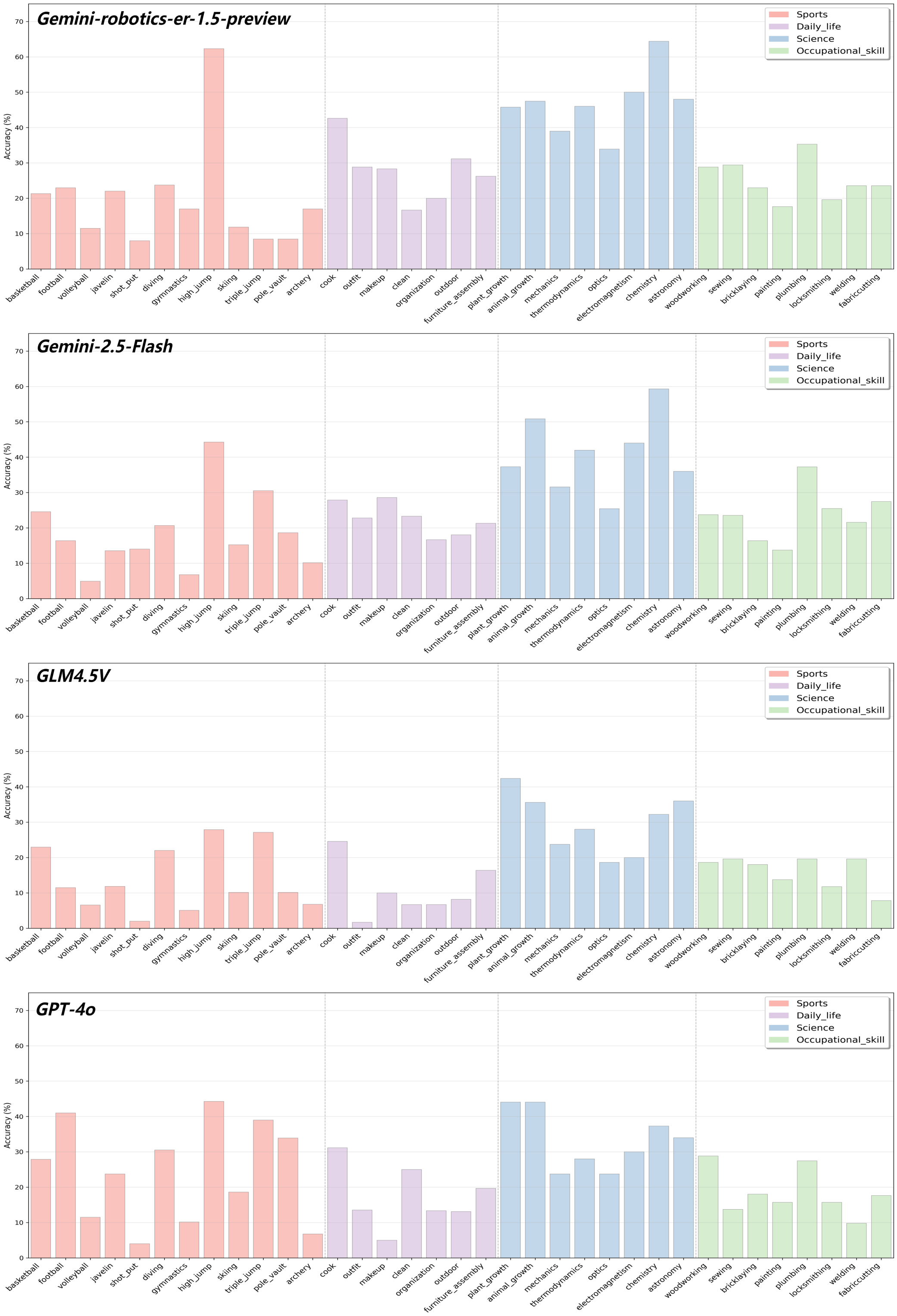}
  \caption{Per-subtype accuracy of GPT-4o, Gemini-2.5-Flash, GLM-4.5V, and Gemini-robotics-er-1.5-preview on the Event Progress Estimation task in the Daily Life domain.}
  \label{fig:daily_exp2}
\end{figure*}

\begin{figure*}
  \centering
\includegraphics[height=0.9\textheight,width=.85\linewidth]{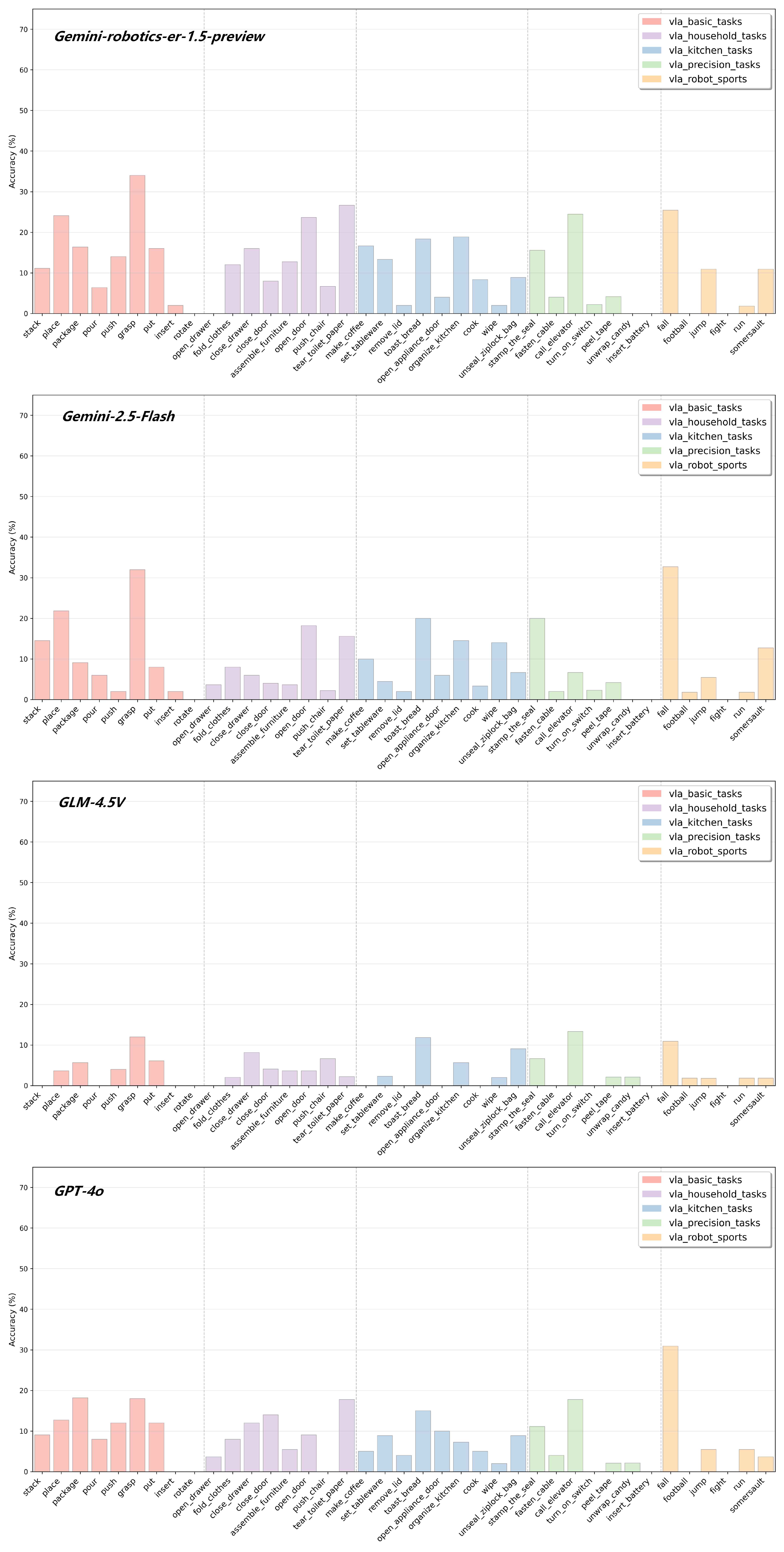}
  \caption{Per-subtype accuracy of GPT-4o, Gemini-2.5-Flash, GLM-4.5V, and Gemini-robotics-er-1.5-preview on the Event Progress Estimation task in the Robot domain.}
  \label{fig:robot_exp2}
\end{figure*}

\begin{figure*}
  \centering
\includegraphics[height=0.9\textheight,width=.85\linewidth]{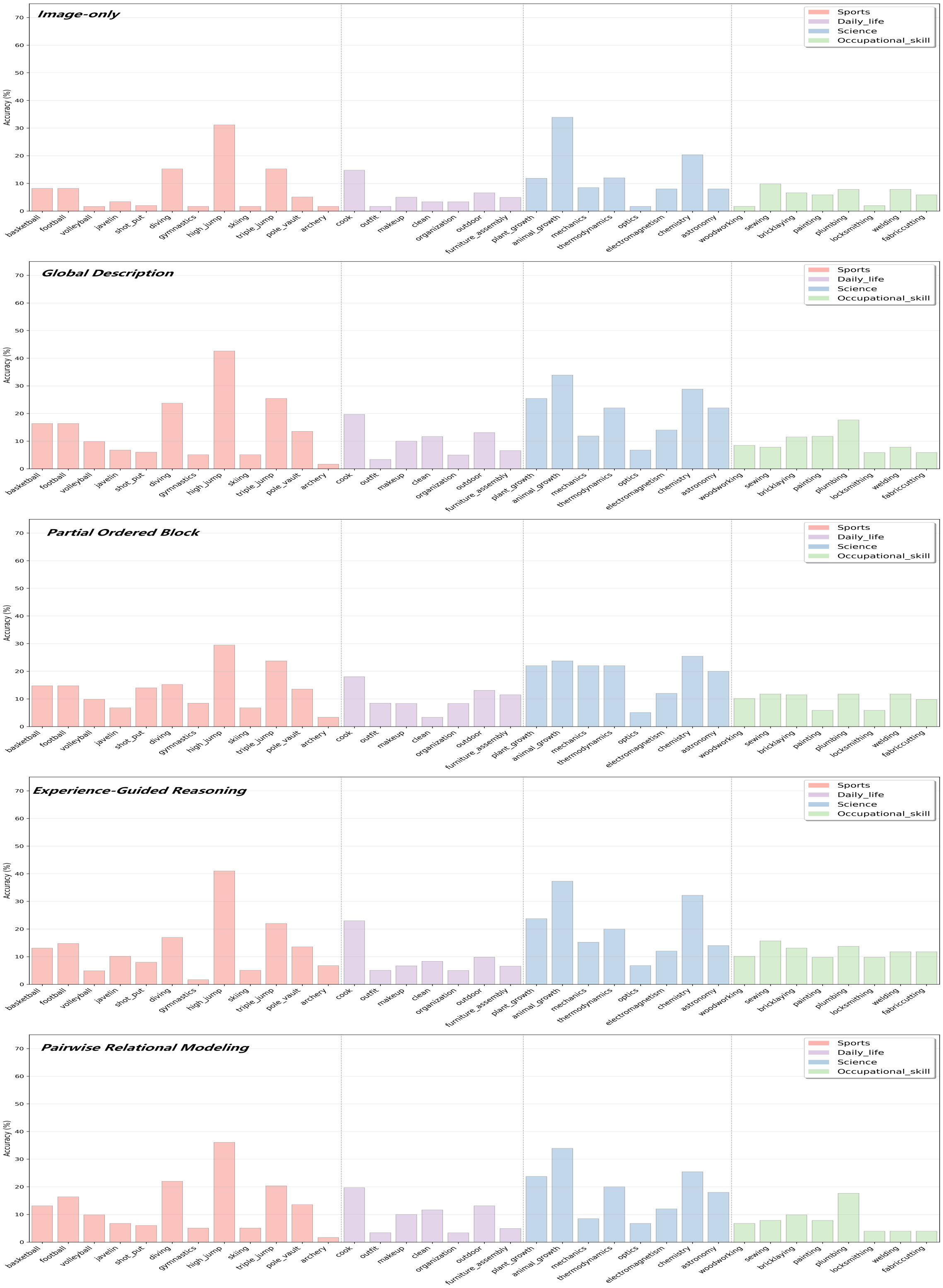}
\caption{Per-subtype accuracy of Qwen3-VL-8B under the Image-Only, Global Description, Partial Ordered Block, Pairwise Relational Modeling, and Experience-Guided Reasoning settings in the Daily Life domain.}
  \label{fig:daily_exp3}
\end{figure*}

\begin{figure*}
  \centering
\includegraphics[height=0.9\textheight,width=.85\linewidth]{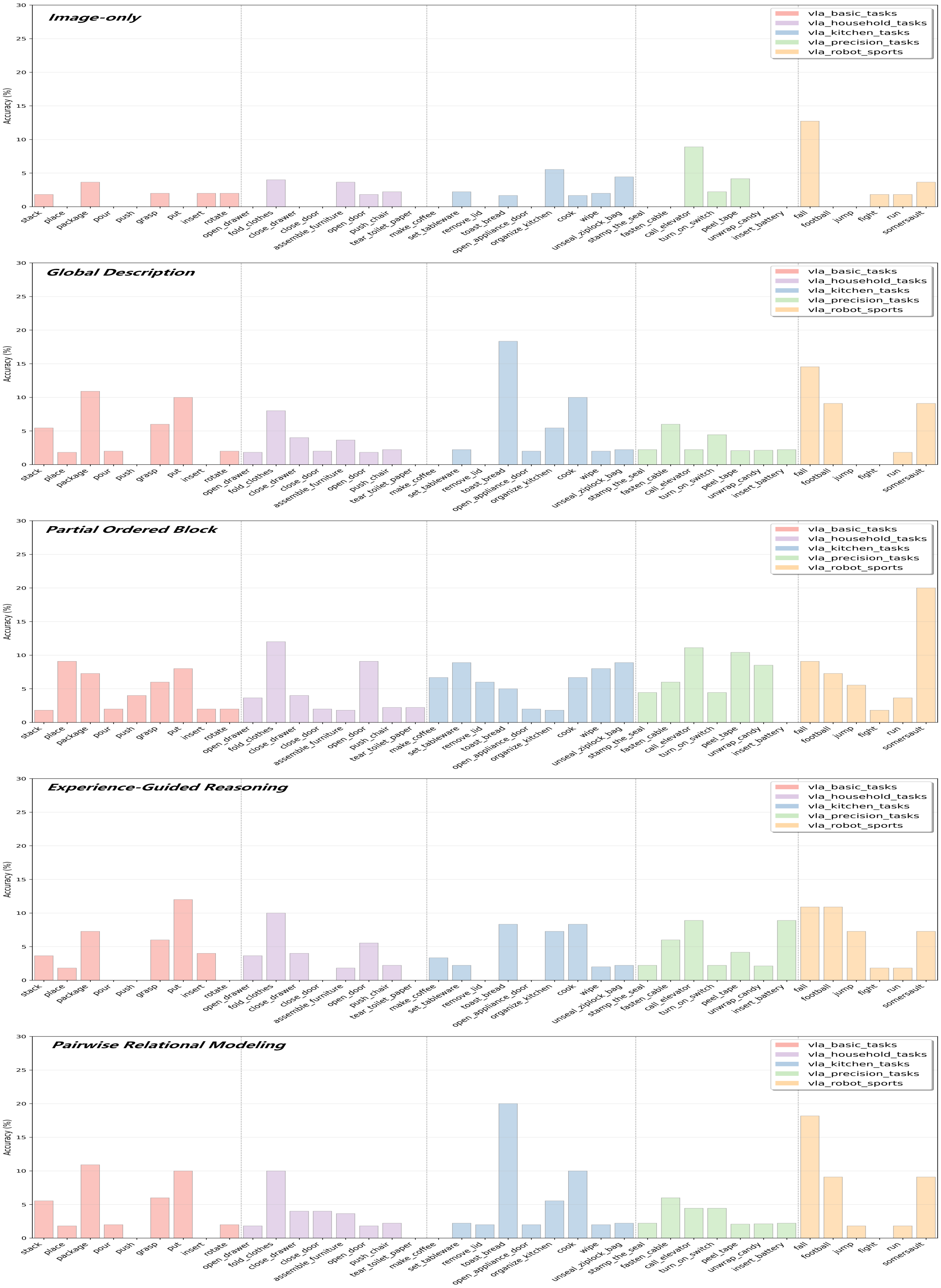}
\caption{Per-subtype accuracy of Qwen3-VL-8B under the
Image-Only, Global Description, Partial Ordered Block,
Pairwise Relational Modeling, and Experience-Guided Reasoning settings in the Robot domain.}
  \label{fig:robot_exp3}
\end{figure*}

Based on the bar charts in Figures~\ref{fig:daily_exp1}, ~\ref{fig:robot_exp1}, ~\ref{fig:daily_exp2}, ~\ref{fig:robot_exp2}, ~\ref{fig:daily_exp3} and~\ref{fig:robot_exp3}, which provide a more detailed breakdown of model accuracy on the Multi-Image Temporal Ordering and Event Progress Estimation tasks, several observations can be made.

The evaluated models generally perform better in the daily life domain than in the robot domain. This gap may reflect the greater visual complexity, domain
specificity, and fine-grained state transitions of robotic
events. Additionally, the models tend to achieve higher accuracy on events with visually distinct stages or strongly constrained procedural structures, such as high jump sequences and chemical experiments. The influence of contextual information also varies across task types, with the Partial Ordered Block condition having the most pronounced effect.

\begin{figure*}
  \centering
  \includegraphics[height=0.85\textheight,width=1.0\linewidth]{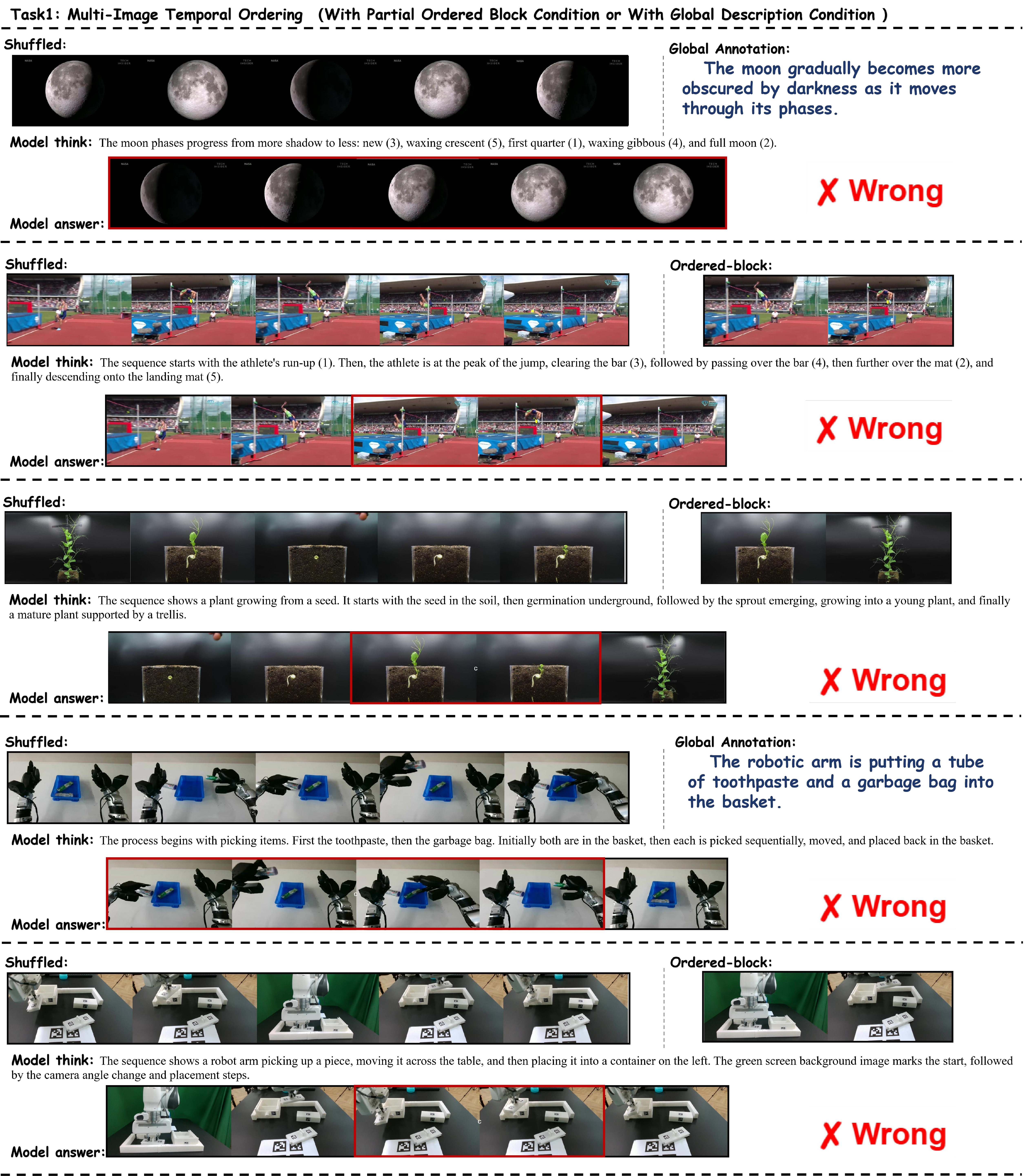}
  \caption{Failure cases in the Multi-Image Temporal Ordering task.}
  \label{fig:task1_false_case}
\end{figure*}

\begin{figure*}
  \centering
  \includegraphics[height=0.85\textheight,width=1.0\linewidth]{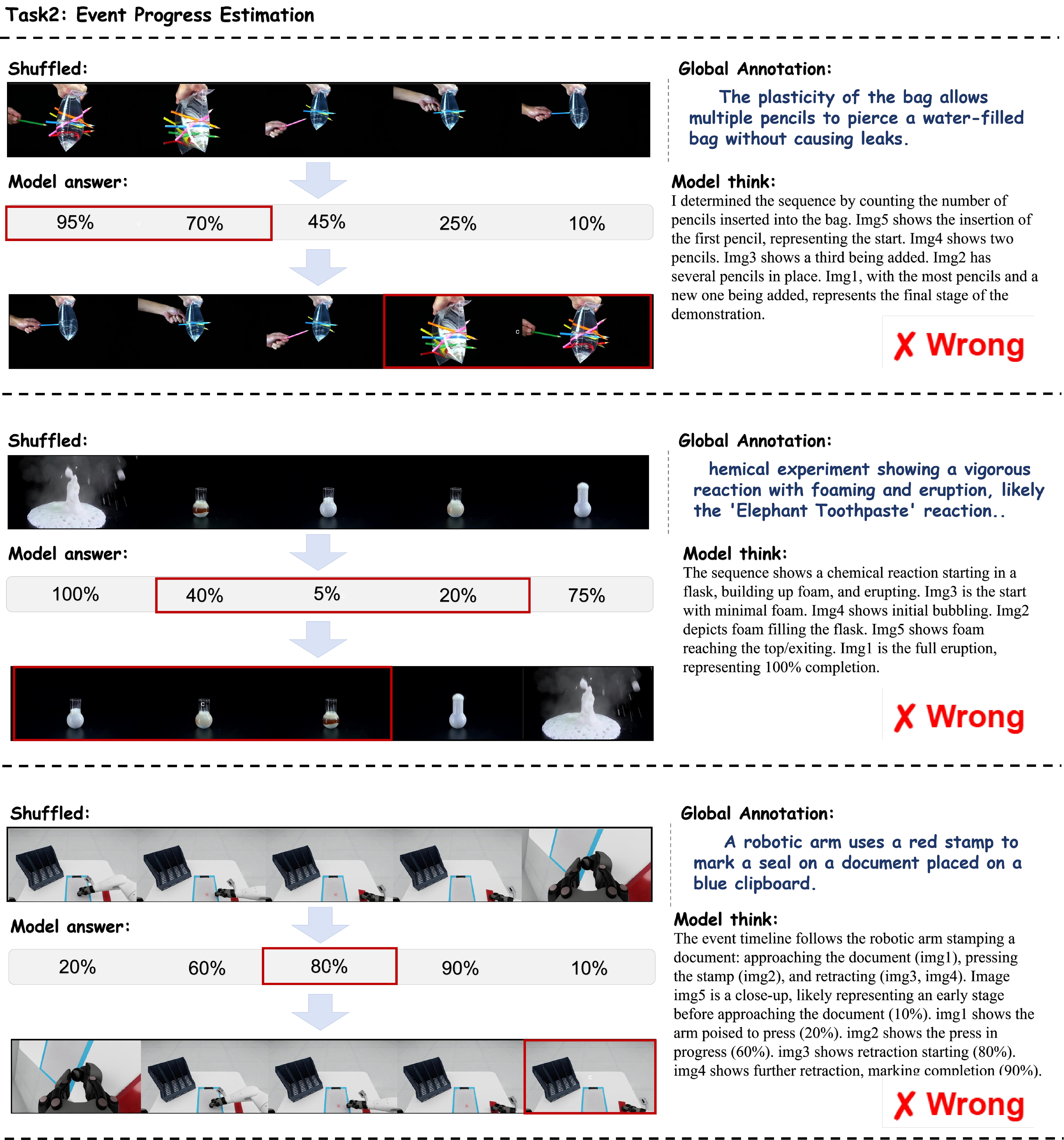}
  \caption{Failure cases in the Event Progress Estimation task.}
  \label{fig:task2_false_case}
\end{figure*}

Despite these category-level differences, our evaluations show that even state-of-the-art models still exhibit substantial limitations on both tasks. We present several representative failure cases in Figures~\ref{fig:task1_false_case} and~\ref{fig:task2_false_case}. Through an in-depth analysis of these examples, the following failure patterns can be observed:

\textbf{1) Violation of Global Event Descriptions:} Models often fail to adequately understand or adhere to the global event annotations provided in the prompts, sometimes even generating sequences completely opposite to the described events. For example, in depicting a lunar eclipse, a model may incorrectly sequence the moon being obscured as a process of gradual revelation.

\textbf{2) Disregard for Local Ordinal Constraints:}
Models frequently fail to strictly follow the partially ordered block constraints specified in the prompts. Even when explicitly instructed that certain image blocks should be treated as contiguous sequence units, models often fragment them in their outputs, disrupting local temporal coherence.

\textbf{3) Contradiction with World Knowledge and Physical Laws:}
The sequencing results often violate common sense and fundamental physical principles. For instance, in a plant growth sequence, models might confuse the order of the "sprouting" and "leafing" stages. In a high jump sequence, they might invert the necessary order between "clearing the bar" and "landing on the mat".

\textbf{4) Weak Perception of Fine-Grained Temporal Intervals:}
When estimating event progression, models struggle to precisely distinguish subtle progression differences between consecutive actions or states that occur within very short time intervals, leading to subsequent errors in temporal ordering.

\textbf{5) Deficiency in Specific Domain Knowledge:}
Models may lack sufficient knowledge of specialized processes, such as chemical reactions, physical experiments, and astronomical phenomena, resulting in incorrect sequencing of irreversible steps or states.

\textbf{6) Inadequate Causal Reasoning Ability:} Models perform poorly in comprehending causal relationships such as "Action A leads to Outcome B." Failure cases frequently exhibit causal inversion, where the model incorrectly places the resultant event before the causal event.

\section{Task Details}
\subsection{Representative Cases}
\begin{figure*}
  \centering
  \includegraphics[height=0.85\textheight,width=1.0\linewidth]{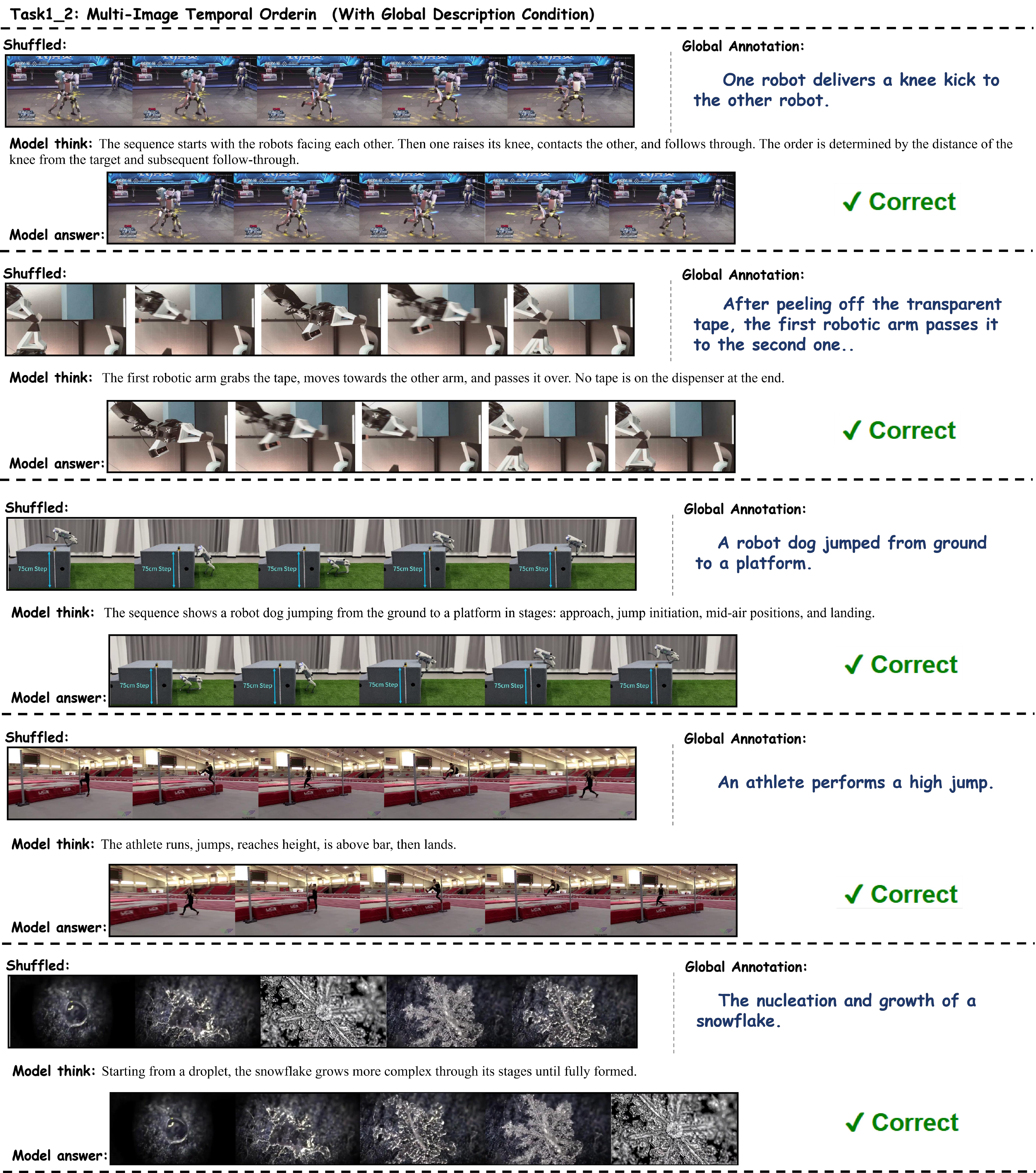}
  \caption{Representative cases from the Multi-Image Temporal Ordering task under the global description condition.}
  \label{fig:task1_2_true_case}
\end{figure*}

\begin{figure*}
  \centering
  \includegraphics[height=0.85\textheight,width=1.0\linewidth]{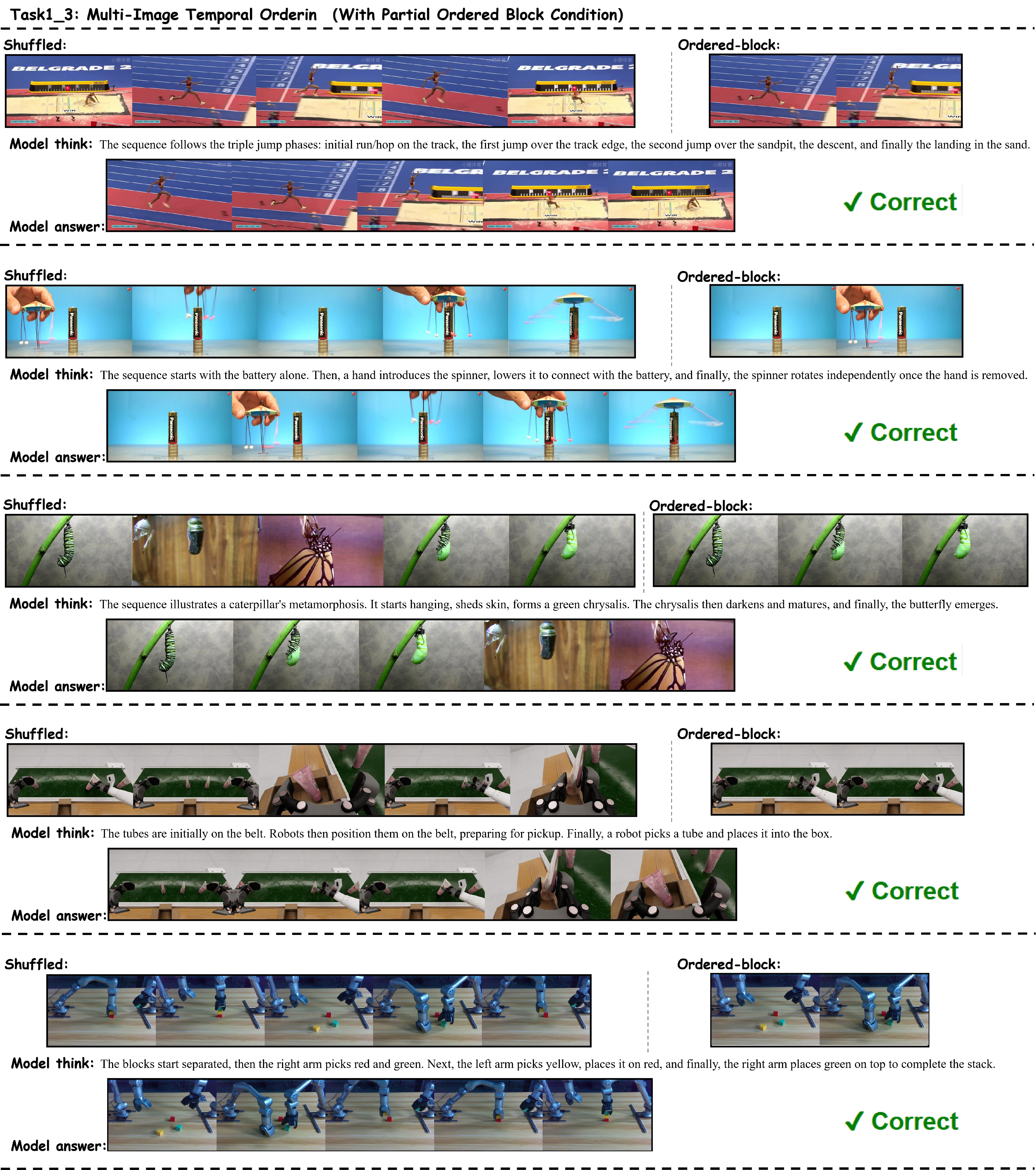}
  \caption{Representative cases from the Multi-Image Temporal Ordering task under the partial ordered block condition.}
  \label{fig:task1_3_true_case}
\end{figure*}

\begin{figure*}
  \centering
  \includegraphics[height=0.85\textheight,width=1.0\linewidth]{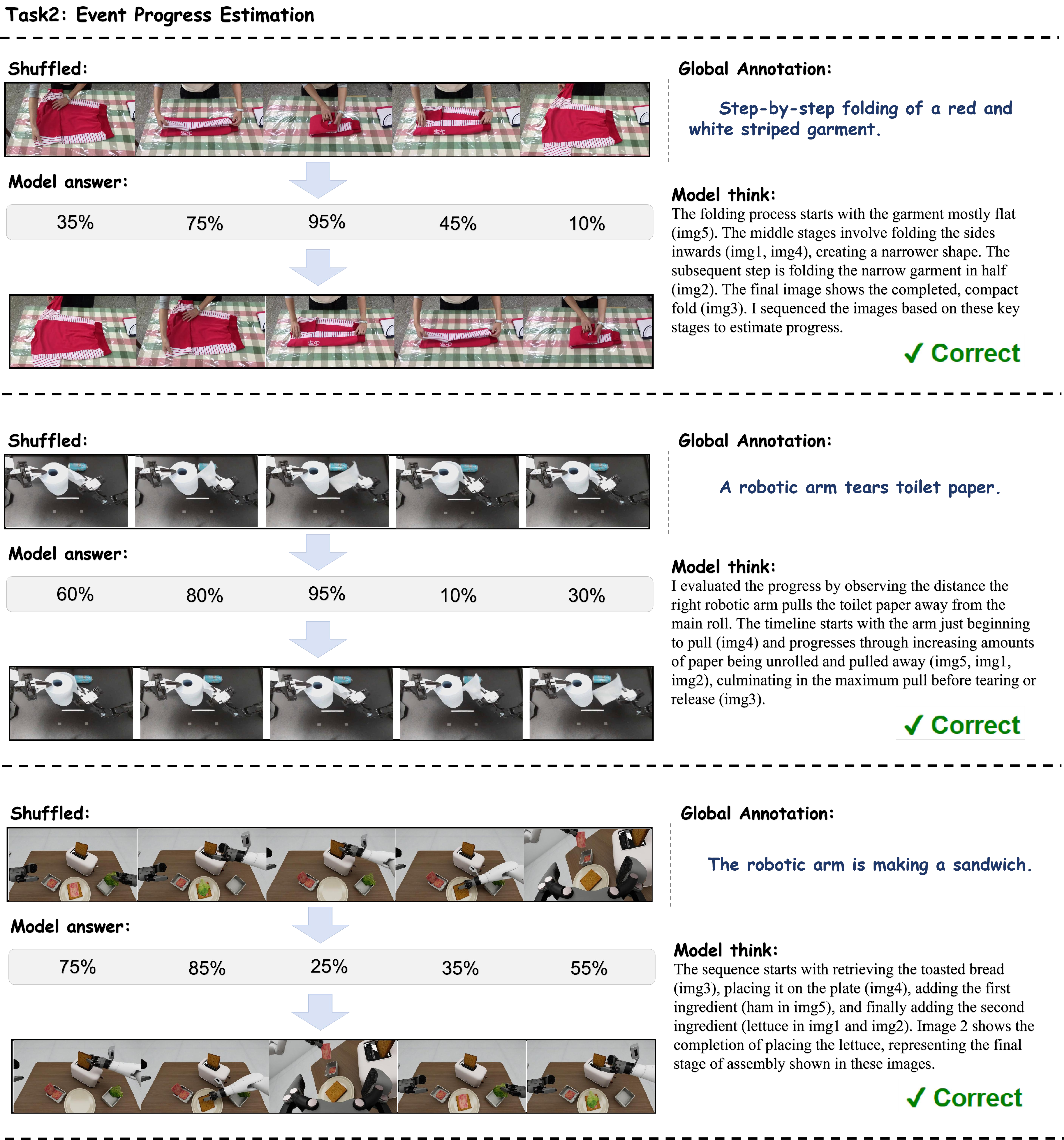}
  \caption{Representative cases from the Event Progress Estimation task.}
  \label{fig:task2_true_case}
\end{figure*}

\begin{figure*}
  \centering
  \includegraphics[height=0.85\textheight,width=1.0\linewidth]{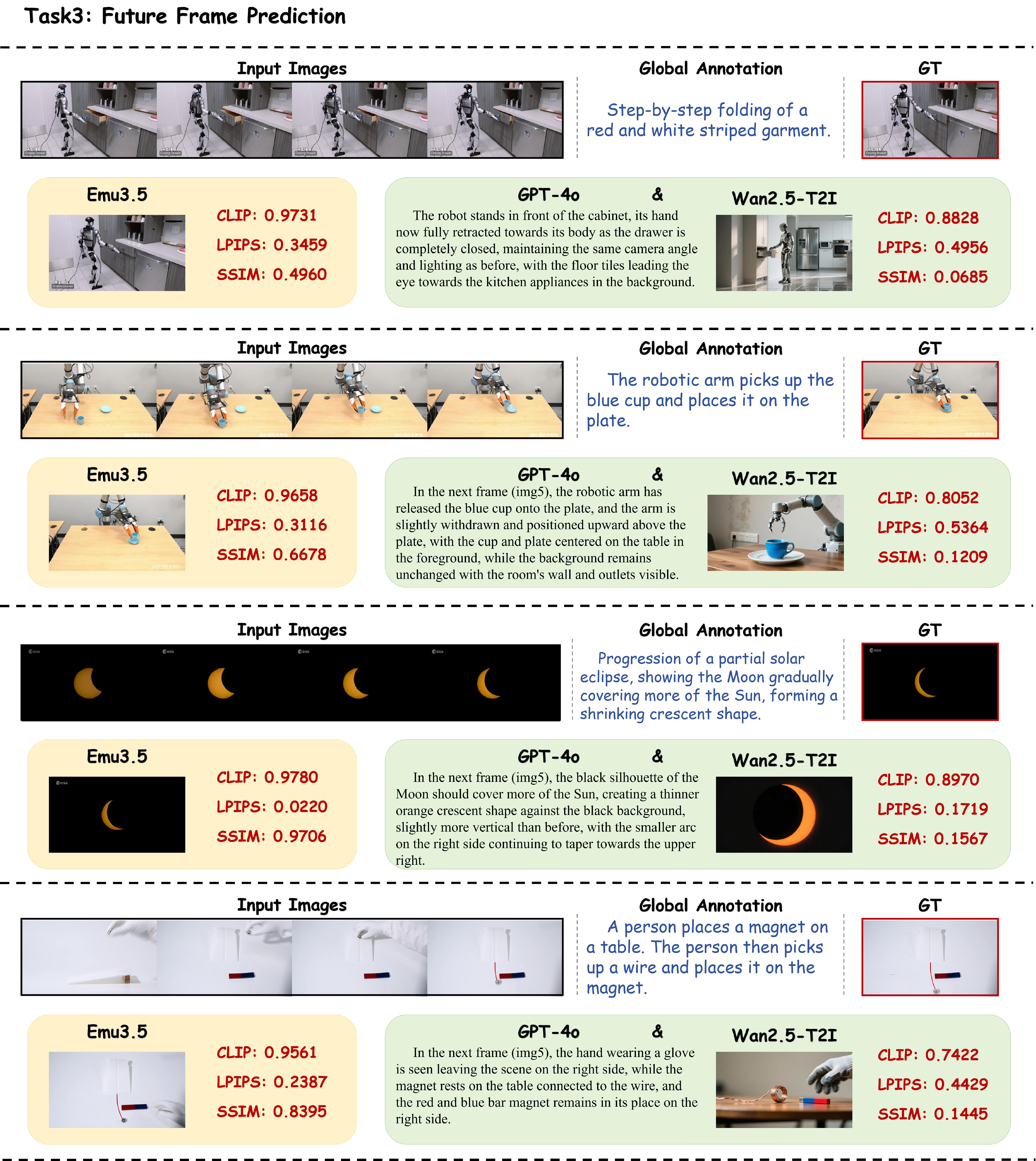}
  \caption{Representative cases from the Future Frame Prediction task.}
  \label{fig:task3_true_case}
\end{figure*}

Representative cases from the core tasks are presented in this subsection, demonstrating typical successful predictions of the models across different temporal reasoning tasks. Together with the failure cases presented above, these examples
provide a more comprehensive understanding of model
capabilities. Figures~\ref{fig:task1_2_true_case}, \ref{fig:task1_3_true_case}, \ref{fig:task2_true_case}, and \ref{fig:task3_true_case} illustrate representative cases from the following four tasks respectively: 1) Multi-image temporal ordering with global description conditioning, 2) Multi-image temporal ordering with partial ordered block conditioning, 3) Event progress estimation, and 4) Future frame prediction.

\subsection{Prompt Formats}
\begin{figure*}
  \centering
  \includegraphics[height=0.85\textheight,width=0.94\textwidth]{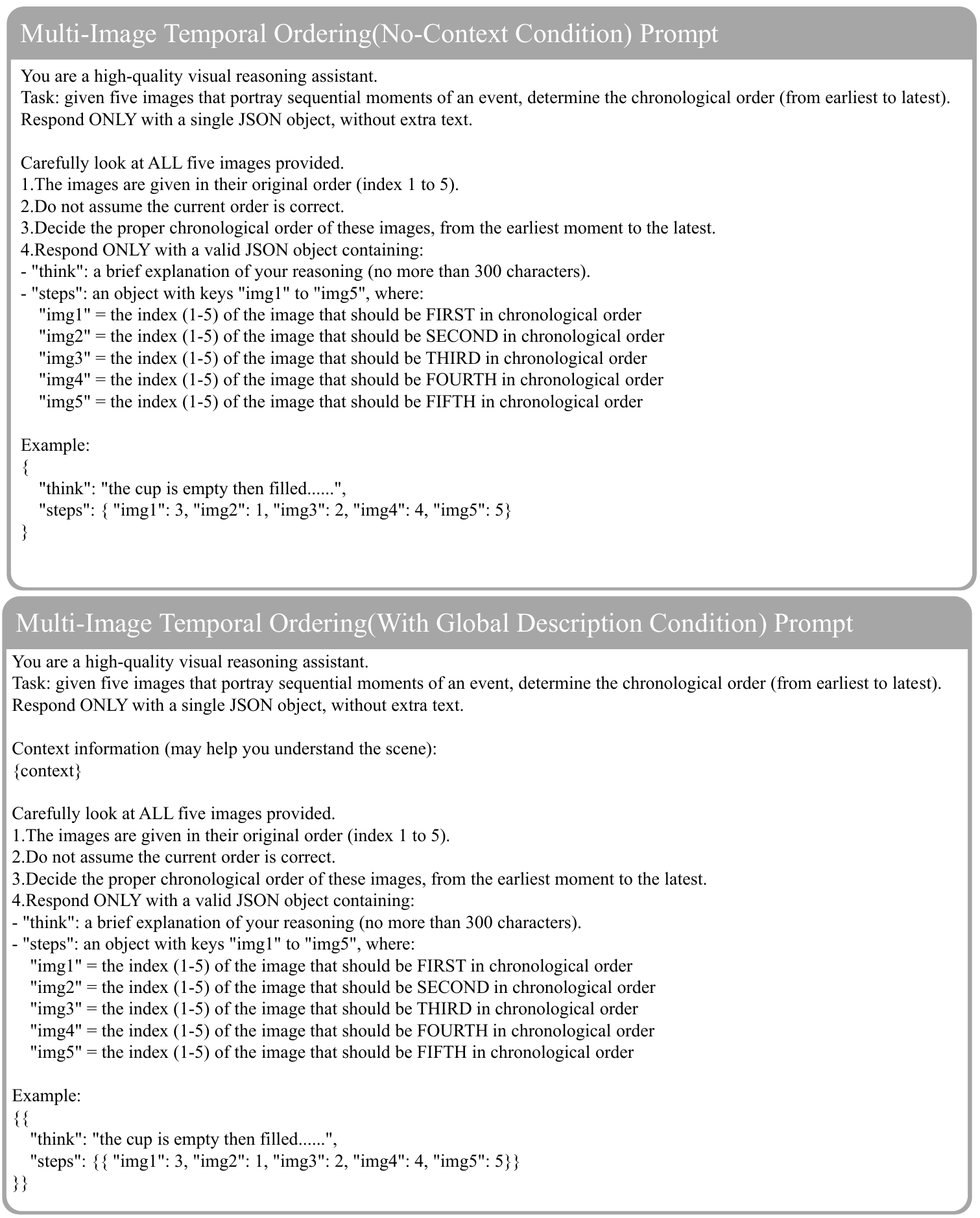}
  \caption{Multi-Image Temporal Ordering (No-Context Condition \& With Global Description Condition) Prompt. }
  \label{fig:task1_1_prompt}
\end{figure*}

\begin{figure*}
  \centering
  \includegraphics[height=0.85\textheight, width=0.94\textwidth]{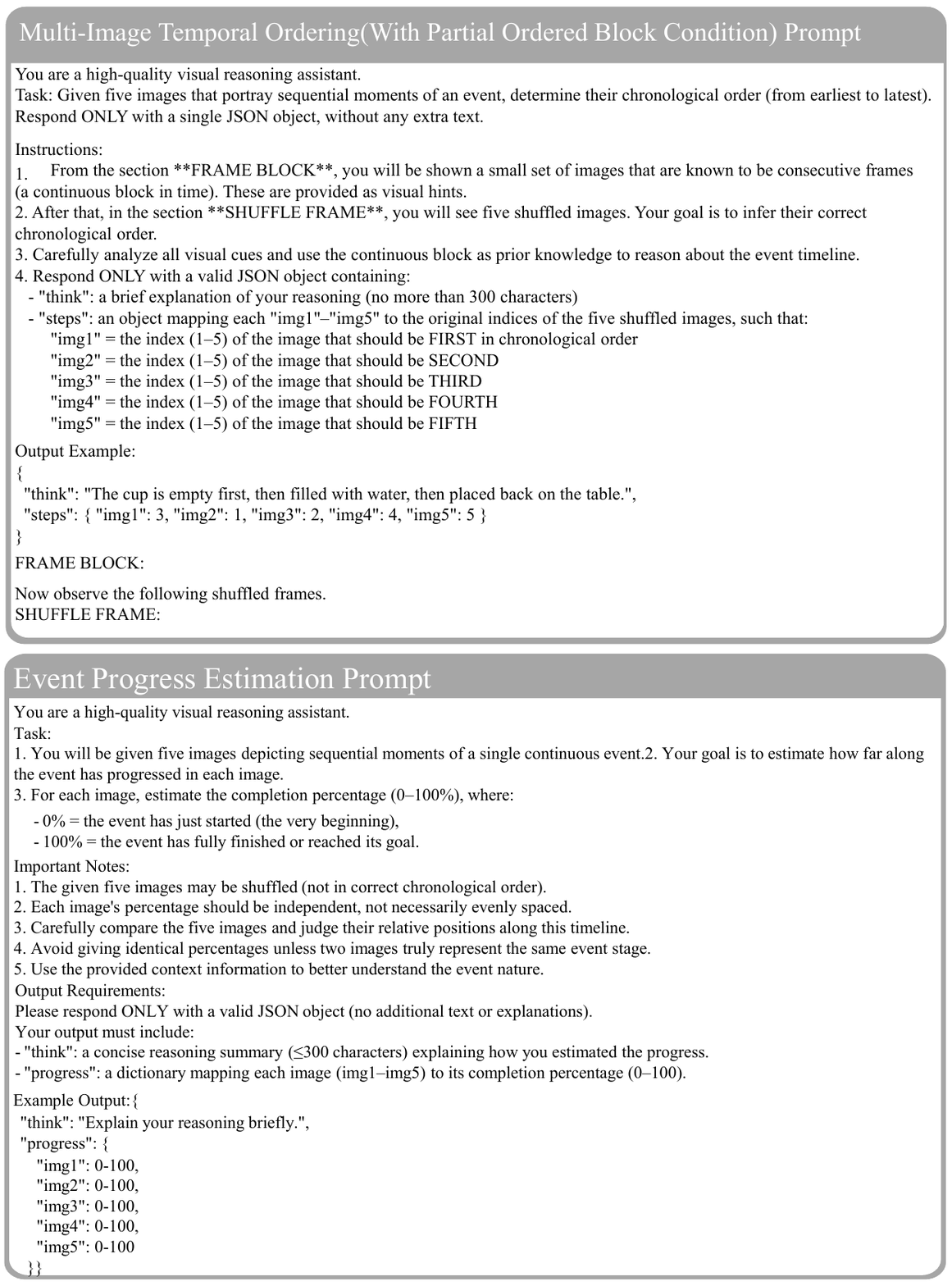}
  \caption{Prompts for Multi-Image Temporal Ordering under the Partial Ordered Block condition and Event Progress
Estimation.}
  \label{fig:task1_3_prompt}
\end{figure*}

\begin{figure*}
  \centering
  \includegraphics[height=0.85\textheight, width=0.94\textwidth]{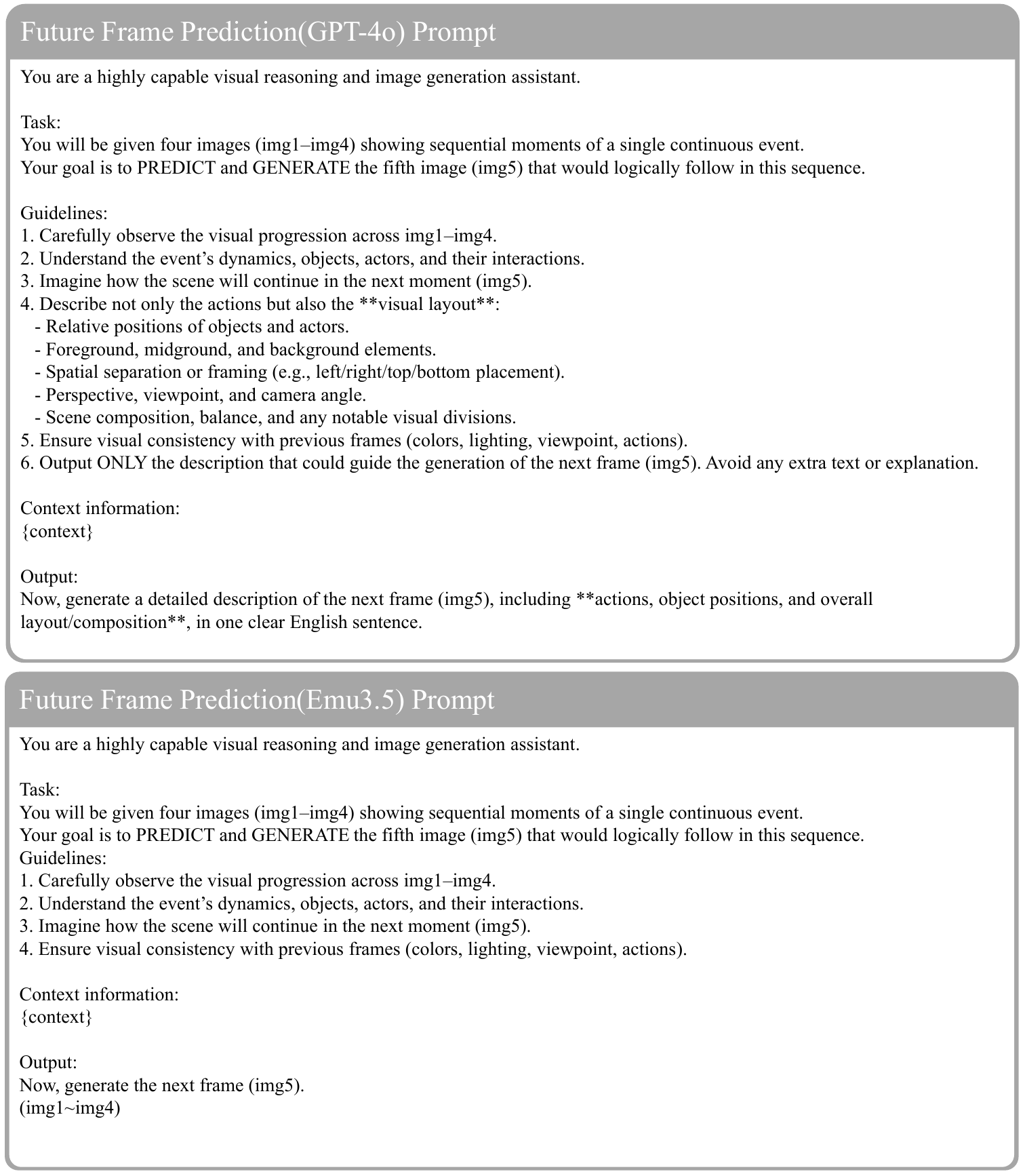}
  \caption{Future Frame Prediction(GPT-4o) Prompt. \& Future Frame Prediction(Emu3.5) Prompt. 
 }
  \label{fig:task3_1_prompt}
\end{figure*}

The specific prompts for each task are provided in Figures~\ref{fig:task1_1_prompt}, \ref{fig:task1_3_prompt}, and \ref{fig:task3_1_prompt}.

\subsection{Supervised Fine-Tuning Details}
\label{app:sft_details}

To investigate the effect of supervised fine-tuning on temporal understanding and reasoning, and to compare it with the training-free strategies, we fine-tune Qwen2.5-VL-7B-Instruct using LoRA. The training data are constructed from Ego-ExoLearn and contain 11,920 samples after preprocessing. All samples are used for training. The data comprise two equally sized subsets: a long-range subset of 5,960 samples, in which five non-consecutive frames are independently sampled from the entire video, and a short-range subset of 5,960 samples, in which five consecutive frames are sampled from a randomly selected starting position. In both subsets, the frames are shuffled and their chronological order
is used as the supervision signal.

The model is trained for five epochs with an effective batch size of 8, an initial learning rate of $1\times10^{-4}$, and the AdamW optimizer. We use a cosine annealing learning-rate schedule with a warm-up ratio of 0.03. Mixed-precision training and gradient checkpointing are enabled to reduce memory usage.
A held-out validation split from \dataset\ that does not
overlap with the reported test set is used for checkpoint
selection, and the checkpoint with the lowest validation loss
is used for evaluation.




\end{document}